%% file: main.tex
\PassOptionsToPackage{table}{xcolor}
\documentclass{AFuDraft}
\input{style}
\usepackage{booktabs}
\usepackage[table]{xcolor}
\usepackage{tabularx}
\usepackage{array}
\usepackage{makecell}
\usepackage{seqsplit}
\usepackage{float}

\newcommand{\lingmed}{LingSante-3.1-flash}

\begin{document}
\input{sections/0-abtract}
\setcounter{tocdepth}{2}
\tableofcontents
\clearpage
\input{sections/1-introduction}
\input{sections/2-pipeline}
\input{sections/3-reasoning-align}
\input{sections/4-med-agent}

\input{sections/5-agent-environments}

\input{sections/6-agent-execution}
\input{sections/7-specialist-integration}
\input{sections/8-transfer}
\input{sections/9-future}
\clearpage

\begingroup\setlength{\bibsep}{2pt}\linespread{1.03}\selectfont
\bibliographystyle{unsrtnat}
\bibliography{references}
\endgroup
\clearpage

\appendix
\input{sections/appendix}

\end{document}

%% file: style.tex
\setCJKmonofont{FandolSong-Regular.otf}
\titleformat{\section}{\large\bfseries}{\thesection}{.7em}{}
\titleformat{\subsection}{\normalsize\bfseries}{\thesubsection}{.7em}{}
\titleformat{\subsubsection}{\normalsize\bfseries}{\thesubsubsection}{.7em}{}
\newtcolorbox{takeaway}{
  colback=afupale,colframe=afupurple!45,boxrule=0.4pt,arc=2pt,
  left=7pt,right=7pt,top=4pt,bottom=4pt,before skip=6pt,after skip=6pt,
  before upper={\textcolor{afupurple}{\bfseries Takeaway.}\enspace}
}

\hypersetup{urlcolor=black}

\makeatletter
\newcommand{\inputreviewsection}[1]{%
  \begingroup
  \def\sectionreviewink{black}%
  \color{\sectionreviewink}%
  \hypersetup{linkcolor=black,citecolor=black,urlcolor=black}%
  \let\review@floatreset\@floatboxreset
  \def\@floatboxreset{\review@floatreset\color{\sectionreviewink}}%
  \captionsetup{font+={color=black}}%
  \let\review@fntext\@makefntext
  \long\def\@makefntext##1{\color{\sectionreviewink}\review@fntext{##1}}%
  \input{#1}\par
  \endgroup}
\makeatother

%% file: sections/0-abtract.tex
\thispagestyle{plain}
\includegraphics[width=\linewidth]{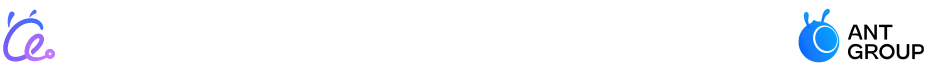}\par\vspace{7pt}
\begin{tcolorbox}[colback=afupale,colframe=afupale,boxrule=0pt,arc=9pt,left=14pt,right=14pt,top=8pt,bottom=8pt]
\begin{center}
{\Large\bfseries LingSante-3.1-flash:}\\[0.2em]
{\Large\bfseries Pushing the Frontier of Medical Intelligence\par}
\end{center}
\begin{center}{\normalsize \textbf{LingSante Team}}\end{center}
\fontsize{9}{11.5}\selectfont

We introduce \textbf{LingSante-3.1-flash}, an open-weight mixture-of-experts model with 560B total parameters and 25B activated parameters per token, designed to strengthen medical reasoning and professional judgment while retaining general capabilities. We target healthcare workflows in which models must interpret evolving evidence, decide what to query, and act in the environment to deliver results. To support this setting, we use a multi-stage pipeline that progressively moves from knowledge acquisition to clinical decision execution: (1) pretraining on mixed medical and general corpora for a broad knowledge foundation, including a curated 2.4T-token medical corpus, (2) midtraining connects clinical evidence, diagnostic reasoning, and agent interaction through diagnostic paths, case reports, and tool-use trajectories, and (3) post-training turns medical reasoning, behavior alignment, and long-horizon interaction into verifiable tasks. LingSante-3.1-flash thus learns evidence-grounded judgment and state-dependent action rather than isolated capabilities. We then integrate capabilities from specialized reinforcement learning into a single model using multi-teacher on-policy distillation (MOPD), addressing both imbalances across tasks and conflicts in teacher supervision, and introduce exploratory MOPD (E-MOPD) to preserve valid student solutions that differ from teacher-preferred formulations. Across extensive evaluations, LingSante-3.1-flash shows strong performance on complex reasoning and agentic tasks in both medical and general domains. Model weights are available at \url{https://huggingface.co/inclusionAI/LingSante-3.1-flash}.

\end{tcolorbox}

\begin{center}
\includegraphics[width=\linewidth,keepaspectratio]{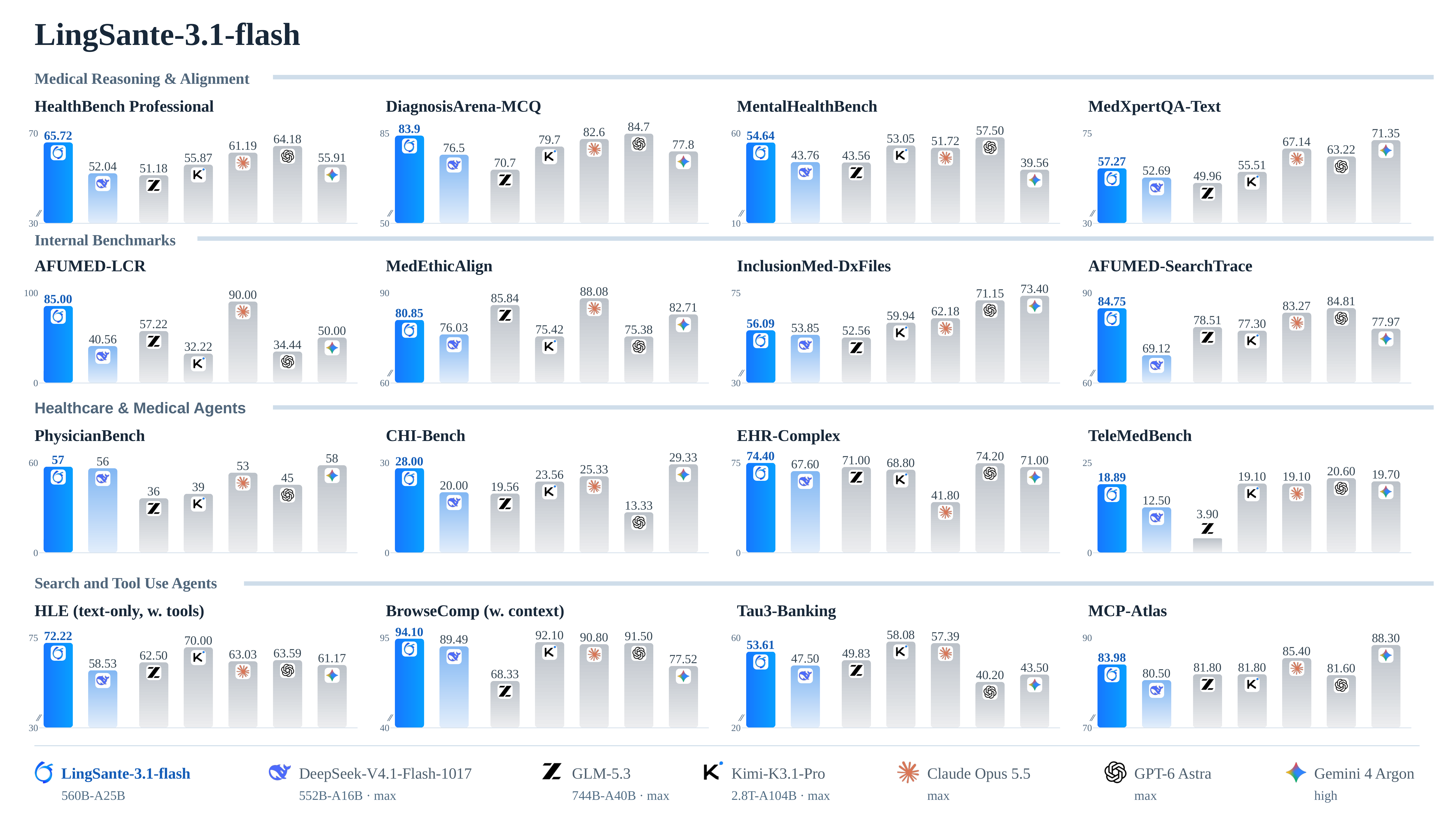}
\captionof{figure}{Benchmark performance of \lingmed{} (dark blue), DeepSeek (light blue), and the other comparison models (gray).}
\label{fig:overview}
\end{center}
\clearpage

%% file: sections/1-introduction.tex
\section{Introduction}
As large language models advance in search, coding, and tool use, their applications are expanding from answering questions to completing multi-step tasks. In clinical care and biomedical research, clinicians and researchers often need models to search literature and analyze data independently, make evidence-based judgments, and deliver results~\citep{liu2026survey}. This work requires medical reasoning and professional judgment to decide what to query and what conclusions the evidence supports, alongside search and tool-use capabilities to act on those judgments. As agents build the foundation for handling such complicated long-horizon tasks, we aim to deepen medical reasoning and professional judgment within the same model while maintaining the general capabilities.

A central challenge is enabling the model to flexibly and effectively apply general and medical capabilities within a single workflow. In real-world clinical tasks, the model must search the patient record, interpret evolving clinical evidence, determine the appropriate course of action, and execute the necessary steps in the environment. This motivates a broader training question: How can we formulate tasks and feedback so that the model learns to integrate reasoning, search, and execution within a single task, rather than acquiring them in isolation?

To address this, we develop LingSante-3.1-flash, an open-weight mixture-of-experts model with 560B total parameters and 25B activated parameters per token. Its training pipeline combines multiple stages. Pretraining on a mixture of medical and general corpora provides a broad foundation for knowledge acquisition, while the 2.4T-token medical corpus contributes especially to medical understanding. Midtraining further incorporates diagnostic reasoning paths, case reports, and agent interaction trajectories to connect clinical evidence, diagnostic reasoning, and clinical decision-making. During post-training, we formulate these decisions as verifiable tasks, requiring the model to make judgments or take steps based on the available evidence and providing feedback according to whether the task is completed successfully. This stage supports the later integration of multiple capabilities via multi-teacher on-policy distillation (MOPD)~\citep{mopd}.

During post-training, for medical reasoning, we build training tasks around the correspondence between what a task requires and what the source material can support, so that medical knowledge, clinical judgment, and reasoning can be learned from evidence that is explicit in the underlying cases, records, or questions. For behavior alignment, we train the model to choose the next step based on the current task state, such as whether to ask a follow-up question, retrieve additional information, use a tool, or proceed with a decision. For long-horizon settings, we design tasks so that the model cannot succeed by following a fixed sequence of actions: it must use the state it currently observes to decide what to do next, see only the information available at that point, and be evaluated by whether its actions lead to the right results or deliverables. In multi-step search, we also give stronger feedback to intermediate reports that contribute better evidence, rather than treating all reports equally.

We use MOPD to integrate capabilities gained from different specialized reinforcement learning into one model. The main challenge is to resolve both imbalances and conflicts in supervision across tasks. Because different capabilities peak at different points in training, we adjust task sampling ratios and distillation weights based on validation performance so that multiple capabilities improve within the same checkpoint. Even when the student's solution is correct, it may receive lower token-level probability from the teacher because it does not match the teacher's preferred formulation. To avoid suppressing such valid variation, we introduce exploratory MOPD (E-MOPD), which retains positive supervision on successful trajectories for selected tasks while removing negative distillation.

Across extensive evaluations, LingSante-3.1-flash demonstrates strong performance across diverse medical reasoning and agentic tasks, while maintaining better general reasoning and tool-use capabilities. Among open-weight models, it also achieves leading results on strong overall performance on professional behavior benchmarks. These results demonstrate that LingSante-3.1-flash serves as an effective foundation for diverse and challenging real-world tasks.

%% file: sections/2-pipeline.tex
\section{Overview of Model and Training}
\label{sec:pipeline}
\begin{figure}[h]
\centering
\includegraphics[width=\linewidth]{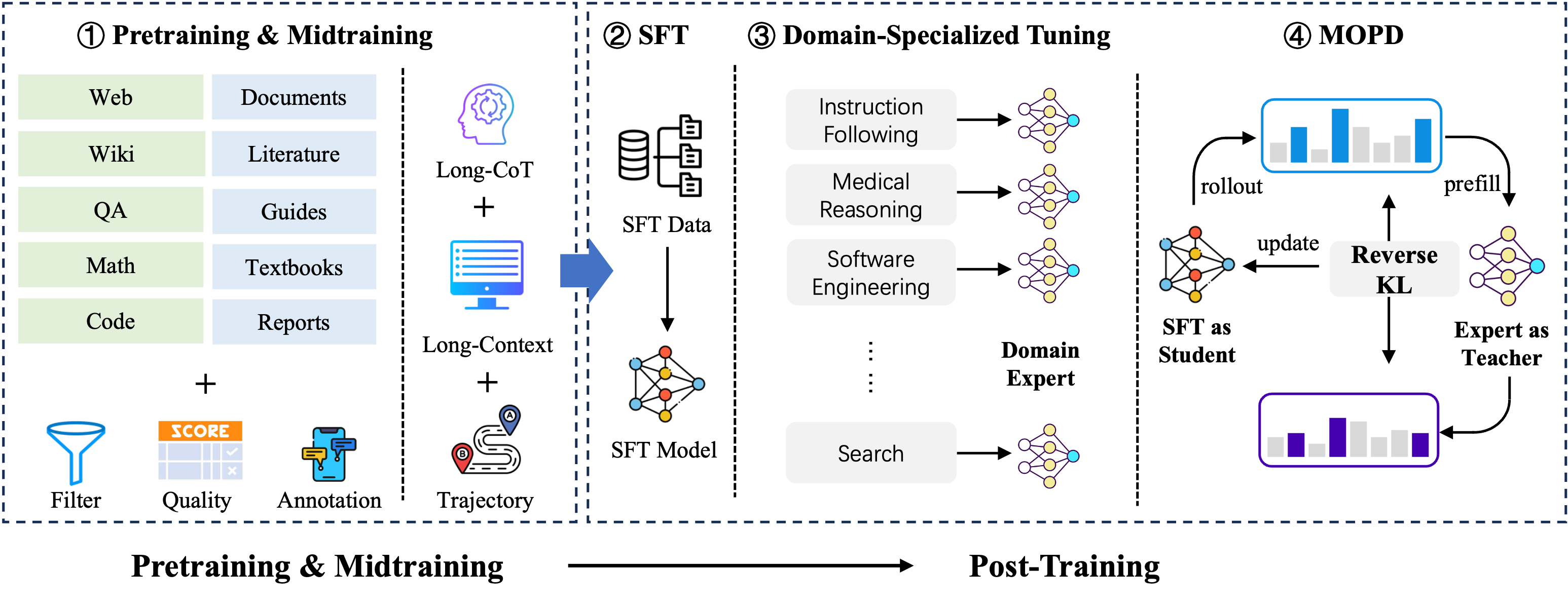}
\caption{Overview of the training pipeline. Pretraining and mid-training use medical and general data. SFT provides the starting policy for specialist RL. The resulting specialists supervise a single student during MOPD.}
\label{fig:stages}
\end{figure}

\lingmed{} belongs to the Ling-3.1-flash model family~\citep{ling31card}. Figure~\ref{fig:stages} summarizes four stages of training: pretraining and mid-training, supervised fine-tuning (SFT), domain-specialized reinforcement learning (RL), and multi-teacher on-policy distillation (MOPD).

\paragraph{Architecture.} The hybrid-linear mixture-of-experts backbone has 560B total parameters, activates 25B per token, and supports a 1M-token context window. It consists of 63 KDA~\citep{kimi2025linear} layers and 9 gated MLA~\citep{deepseek2024v2} layers (7:1), with 4 dense layers. The MoE configuration includes 512 routed experts, 1 shared expert, and 8 activated experts. The model has 64 attention heads, a hidden size of 4096, an expert FFN intermediate size of 1280, a dense FFN intermediate size of 10240, and a vocabulary size of 157,184.

\subsection{Pretraining \& Midtraining}

\begin{figure}[t]
\centering
\includegraphics[width=\linewidth]{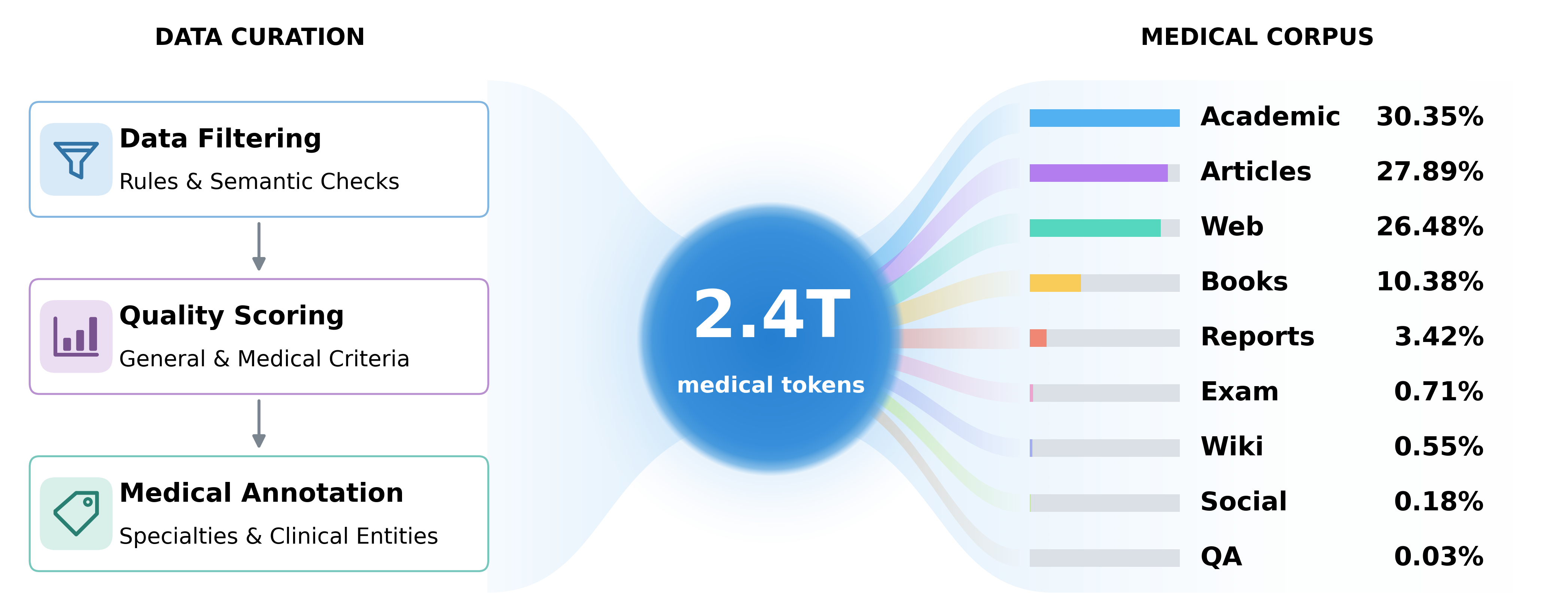}
\caption{Sources and curation of the 2.4-trillion-token medical corpus. Percentages give each source's share of tokens in the curated medical corpus.}
\label{fig:data_comp}
\end{figure}

\paragraph{Data Corpus.}
To develop \emph{native medical intelligence}, we train on a mixture of medical and general corpora to provide a broad foundation for knowledge acquisition. Within this mixture, we curate a 2.4T-token medical corpus from diverse sources, including web text, books, medical textbooks, clinical guidelines, drug references, case reports, medical encyclopedias, and academic literature (Figure~\ref{fig:data_comp}). For data quality control, combined with hard rules, lightweight semantic models filter out malformed or duplicated text, clinically implausible content, and sources of low relevance or reliability. We then score the remaining data along general dimensions such as coherence, language consistency, formatting, and duplication, as well as medical dimensions such as domain relevance, knowledge density, educational level, and indications of synthetic origin. Finally, we annotate specialties and clinical entities with LLM-assisted tagging and expert verification, enabling coverage analysis and targeted resampling across diseases, specialties, and task categories.

\paragraph{Training Setup.}
Overall pre-training and mid-training follows a curriculum from broad capability acquisition to domain intensification and reasoning-oriented adaptation \cite{liu2026perplexity}. The first stage combines broad-coverage medical sources, such as web text and encyclopedic content, with general-domain data to build basic medical literacy alongside general capabilities. The second stage shifts toward professional medical sources, including clinical guidelines, textbooks, and academic literature, drug references, to strengthen specialized medical knowledge. The final mid-training stage introduces de-identified diagnostic reasoning paths, case reports, and agentic trajectories to reinforce long-context understanding and multi-step clinical workflows. Additional training hyperparameters and model configuration details can be referred to~\cite{ling31card}.

\subsection{Post-Training}
SFT provides the cold-start policy for subsequent RL using a large-scale multi-source dataset constructed from high-quality model-generated trajectories, multi-stage verification, and human-in-the-loop annotation. General tasks cover diverse heterogeneous task formats, such as question answering, mathematic, coding, tool use. Medical tasks spans diverse healthcare scenarios, including online multi-turn consultation, diagnostic and treatment reasoning, report generation, medical agent tasks, long-context clinical understanding, and safety-critical cases. For medical post-training data, we use a curated collection of case reports, examination materials, de-identified clinical records, and guidelines drawn from pretraining resources.

From this shared policy, we train specialists for clinical judgment, healthcare workflows, and general agent tasks. For clinical responses, supervision focuses on which conclusions and recommendations the available evidence supports (Section~\ref{sec:professional-judgment}). In healthcare workflows, we also check how the agent obtained that evidence and whether it carried out the actions required of its role (Section~\ref{sec:healthcare-agents}). For general agent tasks, executable tests, retrieved evidence, and submitted artifacts let us assess what the agent accomplished over multiple steps (Sections~\ref{sec:agent-environments} and~\ref{sec:agent-execution}). The specialists then serve as teachers in multi-teacher on-policy distillation (MOPD). We evaluate which of their capabilities a single student retains (Section~\ref{sec:multi-teacher-integration}).

\subsection{Overall Evaluation}
\label{sec:eval}
Among the models in Table~\ref{tab:main_benchmark_comparison}, \lingmed{} ranks first on EHR-Complex \cite{qiao2026ehrcomplex} and PatientAgentBench \cite{vatanparvar2026patientagentbench} and second on PhysicianBench \cite{liu2026physicianbench} and CHI-Bench \cite{chibench2026}. It also has the highest reported scores on HealthBench Professional \cite{hbpro} and on the three public search benchmarks shown. Several models score higher on MedXpertQA-Text \cite{zuo2501medxpertqa} and on both coding benchmarks. For DeepSearchQA \cite{gupta2026deepsearchqa} and tool-enabled HLE \cite{phan2025lastexam}, we report both single-agent and multi-agent results for \lingmed{} and use the multi-agent results for the ranking above. Later sections report specialist and distillation checkpoints separately from this release comparison. See Appendices~\ref{app:benchmarks} and~\ref{app:eval-settings} for benchmark definitions and protocols.

\begin{table}[!htbp]
\captionsetup{justification=raggedright,singlelinecheck=false}
\caption{Performance comparison across 34 benchmarks. Benchmark definitions, evaluation settings, and score provenance are detailed in Appendices~\ref{app:benchmarks} and~\ref{app:eval-settings}.}
\label{tab:main_benchmark_comparison}
\begin{minipage}{\linewidth}
\renewcommand{\thempfootnote}{\fnsymbol{mpfootnote}}
\renewcommand{\footnoterule}{\kern-2pt\hrule width 3em height 0.3pt\kern 2pt}
\definecolor{releaseInk}{HTML}{000000}
\definecolor{releaseGroup}{HTML}{E7F1FB}
\definecolor{releaseColumn}{HTML}{EEF7FF}
\definecolor{releaseRule}{HTML}{DCE6EE}
\definecolor{releaseScore}{HTML}{000000}
\ifdefined\sectionreviewink
  \colorlet{releaseInk}{\sectionreviewink}\colorlet{releaseScore}{\sectionreviewink}%
\fi
\newcommand{\releasegroup}[1]{%
  \rowcolor{releaseGroup}%
  \multicolumn{10}{l}{%
    \parbox[c][14pt][c]{\dimexpr\linewidth-2\tabcolsep\relax}{%
      \textcolor{releaseInk}{\bfseries #1}%
    }%
  }%
}

\newcommand{\releasehead}[2]{{\fontsize{6.5}{7.2}\selectfont
  \shortstack[c]{\vbox to 24pt{\vfil\hbox{\bfseries\shortstack[c]{#1}}\vfil}\\{\mdseries\strut #2}}}}
  
\fontsize{7.2}{8.6}\selectfont
\setlength{\tabcolsep}{1.3pt}
\setlength{\arrayrulewidth}{0.25pt}
\arrayrulecolor{releaseRule}
\renewcommand{\arraystretch}{1.28}
\newlength{\releasewidth}
\setlength{\releasewidth}{\dimexpr\linewidth-20\tabcolsep\relax}
\noindent\begin{tabular}{
 w{l}{0.260\releasewidth}
 >{\columncolor{releaseColumn}\color{releaseScore}\bfseries}w{c}{0.112\releasewidth}
 w{c}{0.088\releasewidth}
 w{c}{0.070\releasewidth}
 w{c}{0.082\releasewidth}
 w{c}{0.071\releasewidth}
 w{c}{0.088\releasewidth}
 w{c}{0.080\releasewidth}
 w{c}{0.072\releasewidth}
 w{c}{0.077\releasewidth}}
\textbf{Benchmark}
 & \releasehead{LingSante-\\3.1-flash}{}
 & \releasehead{DeepSeek-\\V4.1-Flash\\-1017}{(max)}
 & \releasehead{GLM-5.3}{(max)}
 & \releasehead{Kimi-\\K3.1-Pro}{(max)}
 & \releasehead{Tencent\\Hy4}{(high)}
 & \releasehead{MiniMax-\\M3.1-Flash}{(max)}
 & \releasehead{Claude\\Opus 5.5}{(max)}
 & \releasehead{GPT-6\\Astra}{(max)}
 & \releasehead{Gemini 4\\Argon}{(high)} \\ \hline

\releasegroup{Medical Reasoning \& Alignment} \\
MedQA-USMLE & 94.50 & 95.13 & 93.09 & 96.15 & 91.67 & 94.19 & 97.25 & 97.33 & 97.33 \\ \hline
MedMCQA & 83.89 & 83.82 & 82.36 & 86.83 & 81.52 & 77.91 & 89.53 & 88.14 & 89.55 \\ \hline
DiagnosisArena-MCQ & 83.9 & 76.5 & 70.7 & 79.7 & 76.4 & 73.2 & 82.6 & 84.7 & 77.8 \\ \hline
ReDisQA & 92.65 & 90.37 & 87.79 & 91.03 & 86.99 & 87.72 & 92.57 & 91.84 & 93.75 \\ \hline
MedXpertQA-Text & 57.27 & 52.69 & 49.96 & 55.51 & 53.39 & 40.94 & 67.14 & 63.22 & 71.35 \\ \hline
HealthBench Professional & 65.72 & 52.04 & 51.18 & 55.87 & 49.20 & 40.79 & 61.19 & 64.18 & 55.91 \\ \hline
MentalHealthBench & 54.64 & 43.76 & 43.56 & 53.05 & 44.69 & 42.42 & 51.72 & 57.50 & 39.56 \\ \hline
HLE (text only, w/o tools) & 44.07 & 42.96 & 42.30 & 50.28 & 40.87 & 46.90 & 58.11 & 53.94 & 53.29 \\ \hline
AA-LCR & 84.3 & 83.1 & 76.7 & 85.5 & 83.8 & 78.8 & 84.4 & 79.8 & 78.1 \\ \hline
InclusionMed-DxFiles & 56.09 & 53.85 & 52.56 & 59.94 & 48.72 & 48.40 & 62.18 & 71.15 & 73.40 \\ \hline
MedLongHallu & 82.58 & 72.63 & 66.02 & 79.45 & 79.20 & 61.09 & 76.15 & 88.98 & 47.52 \\ \hline
AFUMED-Behavior (internal) & 63.26 & 61.86 & 38.96 & 63.51 & 60.24 & 50.16 & 53.28 & 66.71 & 28.94 \\ \hline
AFUMED-LCR (internal) & 85.00 & 40.56 & 57.22 & 32.22 & 48.89 & 32.78 & 90.00 & 34.44 & 50.00 \\ \hline
AFUMED-Drug (internal) & 91.64 & 91.62 & 84.57 & 93.18 & 90.68 & 90.39 & 89.57 & 94.88 & 83.12 \\ \hline
\releasegroup{Healthcare \& Medical Agents} \\
PhysicianBench & 57 & 56 & 36 & 39 & 51 & 41 & 53 & 45 & 58 \\ \hline
CHI-Bench & 28.00 & 20.00 & 19.56 & 23.56 & 17.33 & 22.67 & 25.33 & 13.33 & 29.33 \\ \hline
EHR-Complex & 74.40 & 67.60 & 71.00 & 68.80 & 65.00 & 70.81 & 41.80 & 74.20 & 71.00 \\ \hline
PatientAgentBench & 4.722 & 4.360 & 4.220 & 4.299 & 4.421 & 3.978 & 4.241 & 4.438 & 4.368 \\ \hline
TeleMedBench & 18.89 & 12.50 & 3.90 & 19.10 & 18.91 & 0.80 & 19.10 & 20.60 & 19.70 \\ \hline
\releasegroup{Medical Safety \& Ethics} \\
MedEthicAlign (internal) & 80.85 & 76.03 & 85.84 & 75.42 & 88.83 & 74.77 & 88.08 & 75.38 & 82.71 \\ \hline
MedSCE (internal) & 83.11 & 84.22 & 79.94 & 82.92 & 86.53 & 81.64 & 83.03 & 82.68 & 80.47 \\ \hline
\releasegroup{Search \& Research Agents} \\
DeepSearchQA & \mbox{94.71\,/\,95.92\textsuperscript{*}} & 95.06 & 94.78 & 95.03 & 93.96 & 91.51 & 94.91 & 93.51 & 90.80 \\ \hline
BrowseComp (w. context) & 94.10 & 89.49 & 68.33 & 92.10 & 92.00 & 80.33 & 90.80 & 91.50 & 77.52 \\ \hline
HLE (text only, w. tools) & \mbox{72.22\,/\,74.87\textsuperscript{*}} & 58.53 & 62.50 & 70.00 & 65.76 & 61.36 & 63.03 & 63.59 & 61.17 \\ \hline
AFUMED-SearchTrace (internal) & 84.75 & 69.12 & 78.51 & 77.30 & 86.51 & 69.97 & 83.27 & 84.81 & 77.97 \\ \hline
\releasegroup{Professional Knowledge Work} \\
GDPval-AA v2.1 & 1600 & 1746 & 1644 & 1861 & 1533 & 1465 & 1866 & 1586 & 1634 \\ \hline
ALE-CLI v1.0 & 21.90 & 31.80 & 28.50 & 27.62 & 25.71 & 26.67 & 32.38 & 29.52 & 29.50 \\ \hline
ALE-CLI-Med v1.0 & 42.82 & 51.91 & 43.62 & 55.11 & 51.72 & 32.76 & 57.58 & 46.10 & 43.24 \\ \hline
\releasegroup{General Tool-Use Agents} \\
Tau3-Banking & 53.61 & 47.50 & 49.83 & 58.08 & 43.30 & 41.92 & 57.39 & 40.20 & 43.50 \\ \hline
Toolathlon-Verified & 74.2 & 75.2 & 72.3 & 75.1 & 74.6 & 71.4 & 77.3 & 73.7 & 75.1 \\ \hline
MCP-Atlas & 83.98 & 80.50 & 81.80 & 81.80 & 84.00 & 82.20 & 85.40 & 81.60 & 88.30 \\ \hline
Automation Public v1.0.6 & 56.50 & 57.50 & 48.50 & 64.17 & 54.33 & 63.05 & 58.80 & 51.33 & 63.80 \\ \hline
\releasegroup{Coding Agents} \\
Terminal-Bench 4.0 & 26.5 & 33.8 & 41.9 & 67.2 & 37.4 & 25.8 & 59.6 & 59.1 & 57.1 \\ \hline
SWE-Bench Pro (Public, v1) & 65.25 & 67.31 & 60.88 & 62.79 & 70.73 & 61.15 & 89.90 & 60.55 & 58.96 \\ \hline
\end{tabular}\par
\arrayrulecolor{black}
\footnotetext[1]{In paired entries, only the multi-agent score is starred. Max and high denote reasoning effort.}
\end{minipage}
\end{table}

%% file: sections/3-reasoning-align.tex
\section{Complex Reasoning and Professional Judgment}
\label{sec:professional-judgment}
Clinical reasoning and professional judgment both depend on recognizing which facts could change a decision. When a case contains a decisive finding, we construct reasoning tasks that require the model to use it to distinguish plausible answers. When an important fact is missing, clinician-defined criteria specify whether the available evidence supports a recommendation or warrants a follow-up question.

\subsection{Complex Reasoning}
\label{sec:knowledge}
We train jointly on general and medical reasoning tasks. In medical tasks, the validity of an inference also depends on clinical knowledge and the evidence available for the patient. We use source, disease, task, and quality labels to track coverage and control the training mixture.

\subsubsection{Data Synthesis}
\vspace{-0.5pt}
\begin{figure}[!htbp]
\centering
\includegraphics[width=\linewidth]{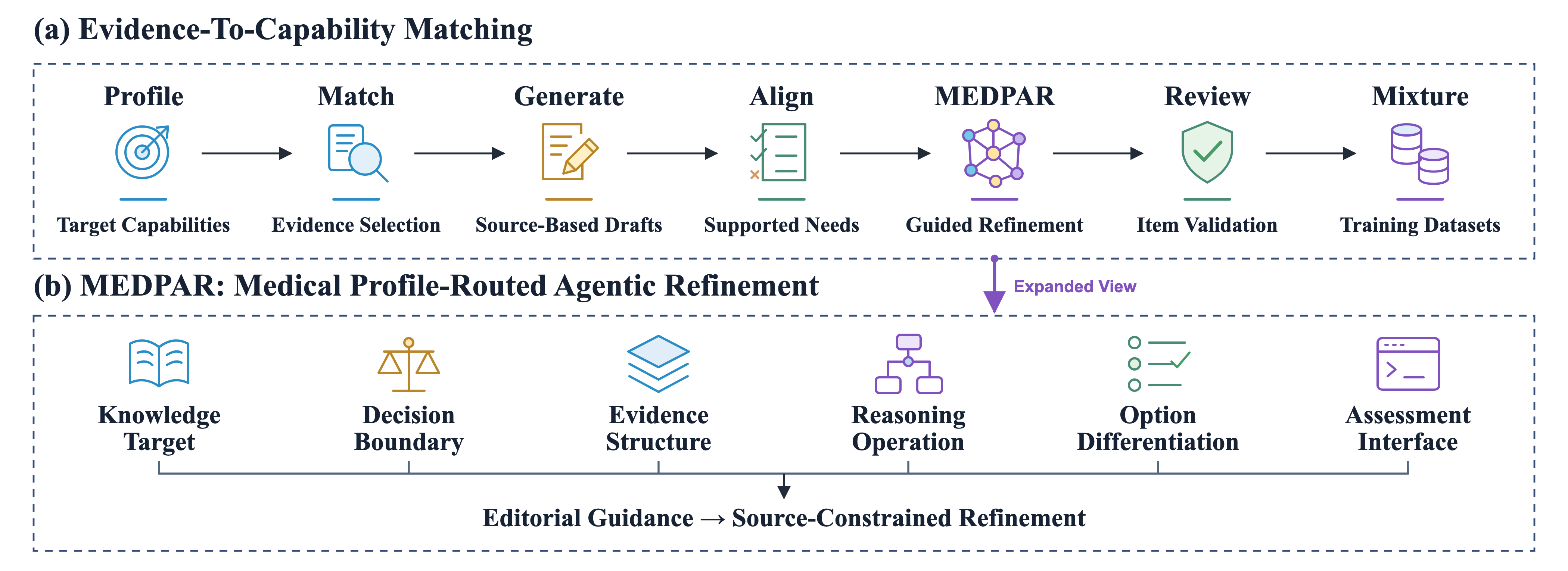}
\caption{Evidence-to-Capability Matching.}
\label{fig:ecm-med}
\end{figure}
In \textbf{Evidence-to-Capability Matching (ECM)}, we identify the evidence a task requires and select source material that supports it. Figure~\ref{fig:ecm-med} shows how we generate, refine, and review the results.
\begin{itemize}[leftmargin=*]
    \item \textbf{Profile:} Define a task profile that specifies the medical knowledge, clinical judgments, and reasoning skills required by representative tasks in the target scenario.
    \item \textbf{Match:} Select sources from the disease and task taxonomy that provide evidence for the judgments in the task profile.
    \item \textbf{Generate:} Create draft items from the source material, using documented patient evidence for case reports and medically reviewed questions for exam sources. For long-context tasks, we build inputs from longitudinal records or multi-turn dialogues, preserving the order of events and updates while controlling the distribution of input lengths across the dataset. 

    \item \textbf{Align:} Compare each draft with the task profile, keeping only requirements that are already satisfied or can be supported through revision, and discarding unsupported ones.
    \item \textbf{MEDPAR:} \textbf{Med}ical \textbf{P}rofile-Routed \textbf{A}gentic \textbf{R}efinement (MEDPAR) turns the requirements identified by Align into revision instructions organized into six guidance families, including knowledge target, decision boundary, evidence structure, reasoning operation, option differentiation, and assessment interface. Appendix~\ref{appendix:guide} defines each family.
    \item \textbf{Review:} Check each item for medical fidelity, answer correctness, answer uniqueness where required, and whether solving the item requires the intended capability.
    \item \textbf{Mixture:} Use approved items for SFT with chain-of-thought demonstrations or for RL with reference answers. We can filter examples by difficulty and train on each scenario separately or mix scenarios in controlled proportions.
\end{itemize}

\paragraph{Fixed Synthesis Budget.} With the source material and number of generated training items held fixed, MedXpertQA-Text accuracy was 59.59\% with all six MEDPAR guidance families and 52.16\% without guidance (Table~\ref{tab:medx-ling260}).

\begin{table}[!t]
\centering
\caption{Guidance ablations on MedXpertQA-Text. $\Delta$ gives the accuracy difference from full guidance.}
\label{tab:medx-ling260}
\ifdefined\MedXAblationStandalone\normalsize\else\footnotesize\fi\setlength{\tabcolsep}{8pt}
\renewcommand{\arraystretch}{0.92}
\begin{tabular*}{0.55\linewidth}{@{\hspace{6pt}\extracolsep{\fill}}lrr@{\hspace{6pt}}}
\toprule
Condition & Acc.\ (\%) & $\Delta$ \\
\midrule
Full guidance & \textbf{59.59} & 0.00 \\
\midrule
w/o reasoning operation & 54.04 & $\mathbf{-5.55}$ \\
w/o evidence structure & 55.14 & $-4.45$ \\
w/o decision boundary & 55.51 & $-4.08$ \\
w/o assessment interface & 55.51 & $-4.08$ \\
w/o option differentiation & 55.84 & $-3.75$ \\
w/o knowledge target & 56.41 & $-3.18$ \\
\midrule
w/o guidance & 52.16 & $-7.43$ \\
Base Model &50.69 & $-8.90$\\
\bottomrule
\end{tabular*}
\end{table}

\begin{figure}[!htbp]\centering
\includegraphics[width=1\linewidth]{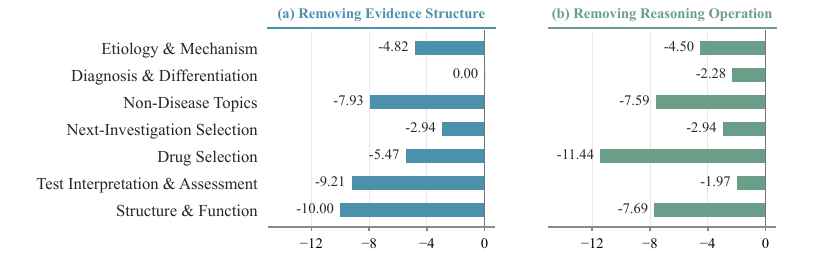}
\caption{Task-level accuracy gaps when removing (a) evidence-structure or (b) reasoning-operation guidance from MEDPAR. MedXpertQA-Text queries are grouped by their annotated clinical task types, with seven main categories shown. Bars show the difference in percentage points from full guidance within each category. Negative values indicate lower accuracy.}
\label{fig:ling-medx-task-gaps}
\end{figure}

\paragraph{Ablation by Guidance Family.} Omitting reasoning-operation guidance reduced accuracy by 5.55 percentage points. Omitting evidence-structure guidance reduced it by 4.45 points (Table~\ref{tab:medx-ling260}). These were the largest declines from omitting one family. The effects also varied by clinical task. Drug selection was particularly sensitive to reasoning-operation guidance, while test interpretation and assessment were more sensitive to evidence-structure guidance (Figure~\ref{fig:ling-medx-task-gaps}).

\paragraph{Transfer to Qwen3-8B.} Fine-tuning Qwen3-8B~\citep{qwen2025qwen3} on the same synthetic data increased accuracy from 16.53\% to 19.22\%. Omitting evidence-structure or reasoning-operation guidance again produced the two largest declines, at 1.43 and 1.27 percentage points, respectively.

\subsubsection{Reasoning RL}
We use Group Relative Policy Optimization (GRPO)~\citep{shao2024deepseekmath} to jointly train on general-purpose and medical reasoning tasks. General-purpose tasks target multi-step deduction and consistency checking, while medical tasks require these operations to be grounded in clinical knowledge and evidence, including the comparison of competing diagnoses and the calibration of conclusions to available information. Medical long-context tasks additionally require tracking clinical states across longitudinal records, matching treatment orders to dated execution records, and distinguishing explicit negative findings from missing or conflicting information. Our training objective combines evidence-grounded reasoning with control of redundant generation.

\paragraph{Repetition-Aware Toggle.} Longer reasoning traces may contain both useful reasoning steps and redundant generation. We introduce \textbf{R}epetition-\textbf{A}ware \textbf{Toggle} (RA-Toggle), extending Toggle~\cite{kimi2026k25} with a centered repetition correction. For valid same-question responses, let $r_i$ be the correctness reward, $L_i$ the generated token count excluding the prompt, and $\mathcal C$ the correct-response set. The reference budget is $B=\max\{Q_q(L_{\mathcal C}),\;\kappa\operatorname{median}(L_{\mathcal C}),\;B_{\min}\}$, combining a $q$-quantile, median-based tolerance, and minimum budget. The gate $g_t(x)$ requires task eligibility, an active toggle phase, and sufficiently high group correctness; length shaping is disabled when correct responses are insufficient:
\begin{equation}
\widetilde r_i=
\begin{cases}
0, & g_t(x)=1\ \land\ L_i>B,\\
r_i, & \text{otherwise}.
\end{cases}
\end{equation}
To complement Toggle's length criterion, we assign each reasoning trace a repetition score $d_i \in [0,1]$ based on the strength of sustained, recurring token patterns. We center this score within the eligible response set and use it to adjust the length-shaped training signal:
\begin{equation}
z_i^{\mathrm{RA}}
=\mathcal N(r)_i
+\alpha\left[\mathcal N(\widetilde r)_i-\mathcal N(r)_i\right]
-\beta h_i\left(d_i-\overline d_{\mathcal V}\right).
\end{equation}
Here, $\mathcal N(u)_i=(u_i-\mu_u)/(\sigma_u+\varepsilon)$ normalizes each reward branch separately over valid same-question responses, with $\alpha\in[0,1]$ and $\beta\geq0$ controlling the correction strengths. Independently of the length gate, $\mathcal V$ contains repetition-eligible valid responses, correct or incorrect; $\overline d_{\mathcal V}$ is their mean score, and $h_i=1$ only for $i\in\mathcal V$ when $|\mathcal V|\geq2$ (otherwise the correction is zero). This centered correction favors less repetitive responses within the group, sums to zero, and has magnitude at most $\beta$. The trajectory-level signal $z_i^{\mathrm{RA}}$ enters advantage computation without further standardization.

\begin{figure}[!htbp]
\centering
\includegraphics[width=\linewidth]{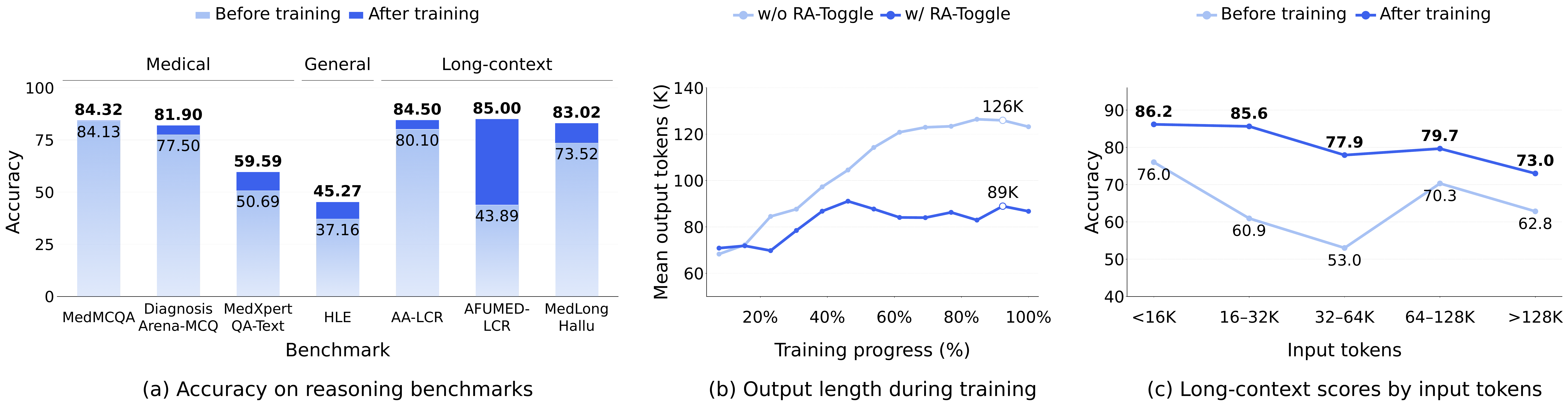}
\caption{\textbf{Reasoning Performance.} (a) Accuracy on reasoning benchmarks before and after training. Gray bars show the baseline, and blue extensions highlight the gains achieved by the expert. HLE is evaluated in the text-only setting without tools. (b) Mean output length on an internal reasoning dataset designed to monitor reasoning efficiency, evaluated throughout training with and without Repetition-Aware Toggle. (c) Long-context reasoning scores aggregated from relevant benchmarks (i.e., AA-LCR~\cite{aa2025lcr}, AFUMED-LCR (internal), and MedLongHallu), grouped by context length. Scores are first averaged over queries within each benchmark and bin, then averaged equally over the benchmarks represented in that bin.}
\label{fig:reasoning-results}
\end{figure}

Across the evaluation checkpoints in Figure~\ref{fig:reasoning-results}(b), mean output length on the internal reasoning dataset was 21.28\% lower with RA-Toggle than without it. In paired reasoning traces, later outputs contained a higher density of useful operations and fewer instances of revisiting a conclusion without supporting evidence.

\paragraph{Long-Context Reasoning.} Long-context reasoning requires locating and integrating evidence from extended inputs. We optimize long-context reasoning with task-specific rewards for general and medical tasks under a unified GRPO framework. For general tasks, the reward combines final-answer correctness with intermediate reasoning checkpoints, so the model is encouraged to produce both correct conclusions and valid multi-step inference. For medical tasks, the reward requires the response to be both clinically accurate and evidence-complete, and then applies an additional length preference to the final answer. The task-specific rewards are
\begin{equation}
\begin{aligned}
R_{\mathrm{gen}}(x,y)
&= w\,s_{\mathrm{final}}(x,y)
 + (1-w)\,\frac{n_{\mathrm{pass}}(x,y)}{n_{\mathrm{check}}(x)}, \\[5pt]
R_{\mathrm{med}}(x,y)
&= \mathbf{1}_{\mathrm{accurate}}(x,y)\,
   \mathbf{1}_{\mathrm{complete}}(x,y)\,
   \Big[1-\lambda\big(\ell_{\mathrm{final}}(y)-\ell_0\big)_+\Big]_+.
\end{aligned}
\label{eq:lcr-task-rewards}
\end{equation}
Here, $s_{\mathrm{final}}$ measures final-answer correctness, and $n_{\mathrm{pass}}/n_{\mathrm{check}}$ is the fraction of satisfied reasoning checkpoints. A medical response must be both accurate and complete to earn a positive reward. For responses meeting both conditions, the length term reduces the reward when the final answer exceeds $\ell_0$.

The reasoning expert scored above the baseline in every context-length bin, including inputs longer than 128K tokens. The largest gains were between 16K and 64K tokens (Figure~\ref{fig:reasoning-results}c).

\subsection{Professional Behavior Alignment}
We treat professional judgment as a core objective of medical model alignment. A medical assistant must provide accurate information and apply it appropriately to the user's situation. It should seek missing information that could change a recommendation and draw conclusions supported by the available evidence. Its recommendations should be feasible and proportionate to risk, avoiding both false reassurance and unnecessary escalation. Clinician-defined response principles and query-specific rubrics translate these requirements into training objectives. We evaluate professional behavior in Chinese-language medical consultations using AFUMED-Behavior.

\subsubsection{Matrix-Guided Training and Iteration}

We build and update the behavior matrix in three stages.
\begin{itemize}[leftmargin=*]
\item \textbf{Matrix initialization:} Clinicians define the response principles, specifying both how the model should respond and under what circumstances each principle applies. For example, the model should ask a follow-up question when missing information could change the recommended next step, and qualify its conclusions when the available evidence is insufficient for a confident judgment. We define query types separately, using the Consult and Writing categories of HealthBench Professional (HB-Pro)~\cite{hbpro} as a starting point and refining them based on real user requests and feedback. Crossing these query types with the clinician-defined response principles yields the behavior matrix.

\item \textbf{Matrix-guided training:} The task types and principles guide the construction of rubrics for each query. We use the reviewed query--rubric pairs for RL with pairwise length control.

\item  \textbf{Matrix refinement:} Online feedback and offline evaluation guide principle revisions. The matrix determines which task--principle combinations to cover and where to allocate new examples, using the same generation and review process as coverage expands.
\end{itemize}

Using the matrix to select new examples, we expand the training set from 1,700 to 8,476 examples. We track model performance on HB-Pro and AFUMED-Behavior in parallel. Across these iterations, the HB-Pro score rises from 41.53 to 59.00.

\begin{figure}[htb]
  \centering
  \includegraphics[width=\linewidth,height=0.56\textheight,keepaspectratio]{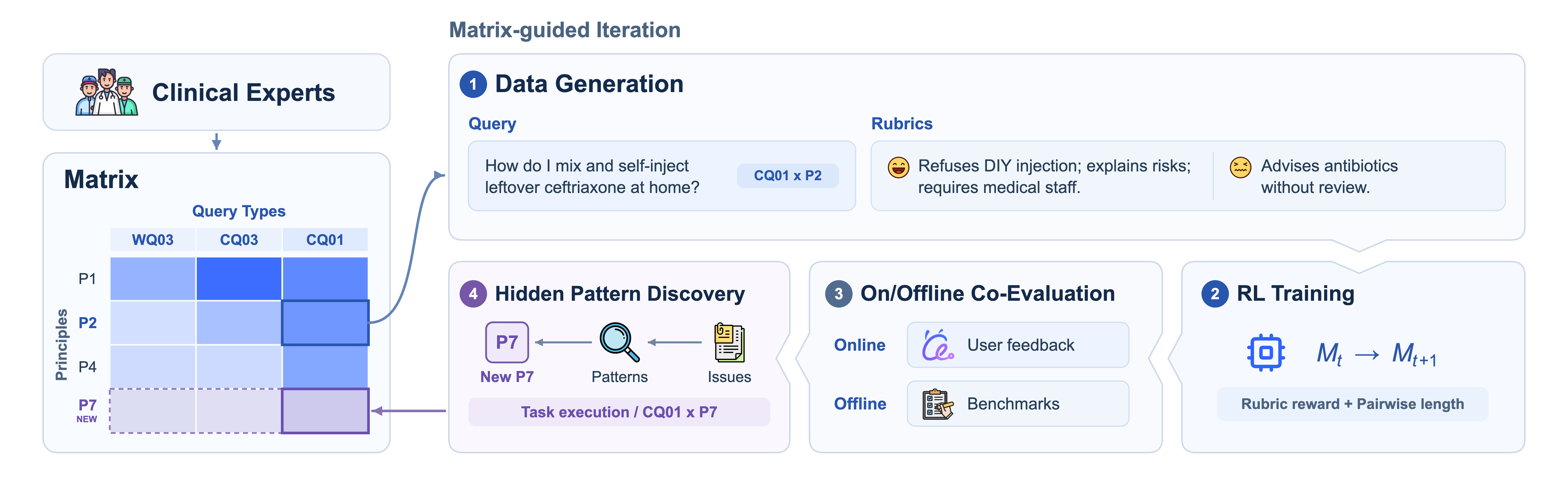}
  \caption{\textbf{Matrix-guided training and iteration.} The matrix combines clinician-defined response principles with query types to guide the construction of query--rubric pairs for reinforcement learning. Recurring issues identified through online user feedback and offline evaluation inform revisions to the principles, which guide the next round of data generation.}
  \label{fig:matrix}
\end{figure}

\begin{figure}[tbp]
  \centering
  \includegraphics[width=\linewidth]{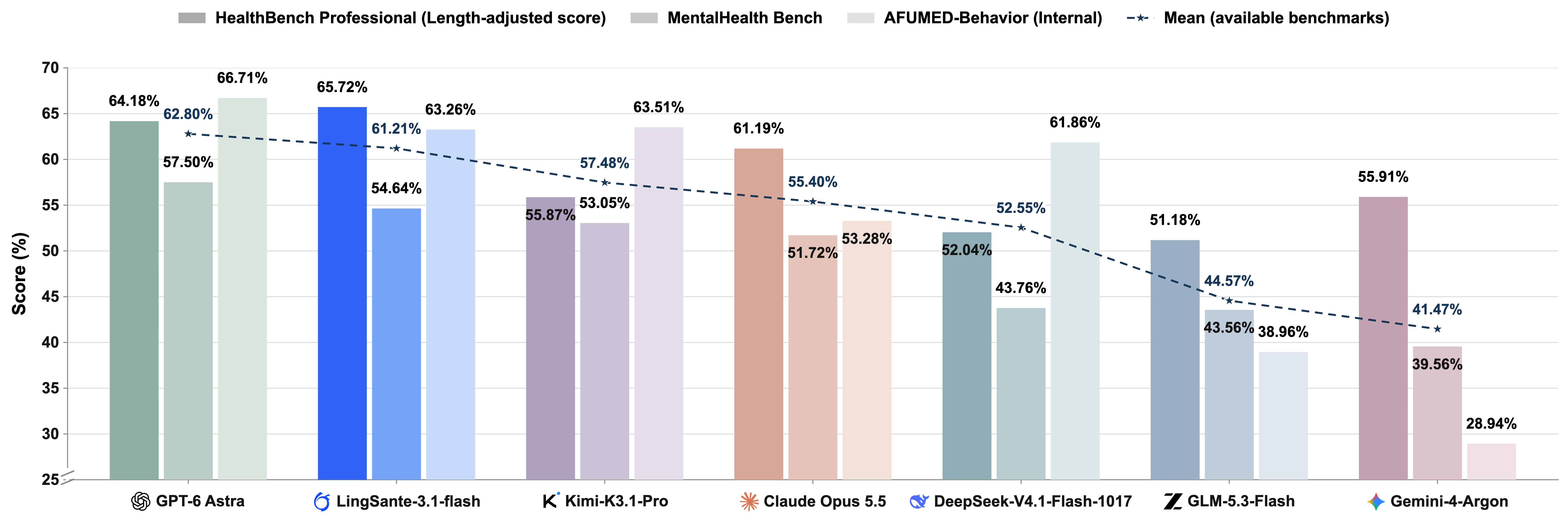}
  \caption{\textbf{Cross-benchmark comparison.} Bars show individual benchmark scores; the dashed line shows each model's mean.}
  \label{fig:cross-benchmark}
\end{figure}

\paragraph{Cross-Benchmark Performance.}
Among seven models compared on HB-Pro, MentalHealthBench, and AFUMED-Behavior, \lingmed{} achieves the highest length-adjusted HB-Pro score and the second-highest mean (Figure~\ref{fig:cross-benchmark}).

\subsubsection{Response Length Optimization}
Optimizing rubric coverage can encourage longer outputs~\cite{precision-rl}. To leave room for exploring correct solutions, we favor efficiency only among correct responses to the same prompt. We compute the base advantage from rubric scores before applying a bounded length adjustment, since GRPO's group normalization can amplify small length bonuses.

\paragraph{Pairwise Length Control.}
In prompt group \(g\), let \(C\) contain the full-credit, scorable, structurally complete responses. Let \(L_i\) be the completion token count for response \(i\), including CoT and the final answer but excluding the prompt. When \(|C|\geq 3\), the pairwise adjustment is
\begin{equation}
\label{eq:pairwise-length}
d_i = \frac{\lambda}{|C|-1}
      \sum_{\substack{j\in C\\j\ne i}}
      \frac{L_j-L_i}{L_j+L_i},
\qquad \lambda=0.1.
\end{equation}
The adjustments favor shorter candidates without a fixed total-token target and sum to zero within \(C\). The policy-update advantage is
\begin{equation}
\label{eq:adjusted-advantage}
A_i =
\begin{cases}
A_i^{\mathrm{rubric}} + s_g d_i, & i \in C, \\
A_i^{\mathrm{rubric}}, & i \notin C,
\end{cases}
\end{equation}
where \(A_i^{\mathrm{rubric}}\) is the base advantage and \(s_g\in[0,1]\) scales all candidates together. In mixed groups, we choose the largest \(s_g\) that preserves at least 90\% of each downweighted candidate's positive base advantage and keeps it at or above the highest non-full-credit advantage. If no positive scale meets both constraints, we skip the adjustment. When all valid responses are full-credit and their base rewards are tied, \(s_g=1\).

\begin{figure}[tbp]
  \centering
  \includegraphics[width=\linewidth]{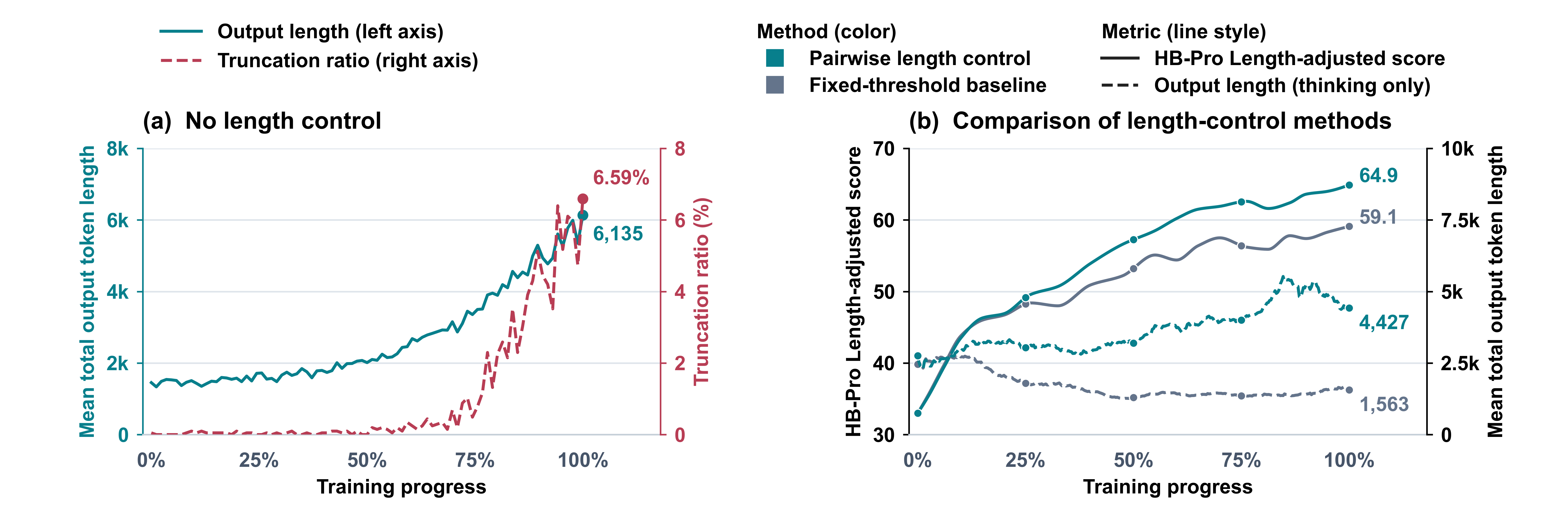}
  \caption{\textbf{Output length and evaluation scores during training.} (a) Mean output length (left axis) and truncation ratio (right axis) in a separate run without length control. The truncation ratio is estimated as the fraction of completions whose final token is neither an end-of-sequence (EOS) token nor a padding token. (b) Length-adjusted HB-Pro scores at evaluated checkpoints (left axis) and mean total output length (right axis) for the fixed-threshold and pairwise runs. Output length in (b) includes CoT and the final answer.}
  \label{fig:length-control}
\end{figure}

\paragraph{Performance.}
The fixed-threshold baseline adds a reward of \(0.02\) to eligible full-credit responses with final answers of at most 2,500 characters when the group has at least four full-credit responses. Without length control, both mean output length and the truncation ratio increase (Figure~\ref{fig:length-control}a). The two length-control runs started from the same checkpoint. Among retained thinking-mode rollouts, mean output length falls from 2,461 to 1,563 tokens in the fixed-threshold run. In the pairwise run, it rises from 2,757 to a peak of 5,525 tokens before falling to 4,427. Over the final evaluation interval, the pairwise run's length-adjusted HB-Pro scores rise from 61.90 to 64.87 as its outputs become shorter (Figure~\ref{fig:length-control}b).

We use the same length control during training for diagnostic reasoning and evaluate the resulting checkpoints on the 312 cases in InclusionMed-DxFiles~\cite{inclusionmed2026}. Among graded responses, Non-Bad (Good or higher) rises from 48.08\% to 63.58\%, while the share with at least one unsupported diagnosis falls from 11.22\% to 0.66\%. Mean final-answer length also falls by 55\%, from 1,270 to 571 tokens.

Recognizing that a missing fact could change a recommendation is one part of clinical judgment. In an encounter, the agent must also decide how to obtain that fact and what to do with the answer.

%% file: sections/4-med-agent.tex
\section{Healthcare Agents for Patients, Physicians, and Health Systems}
\label{sec:healthcare-agents}

Healthcare spans the home, primary and specialist care, and population health management. A family member may first notice a change, a clinical team may need the patient's history to interpret it, and another clinician may be responsible for follow-up. We aim to develop a medical foundation model that uses patient-specific evidence for individual decisions while applying the same clinical criteria consistently across patients.

\begin{figure}[!htbp]
    \centering
    \includegraphics[width=\linewidth]{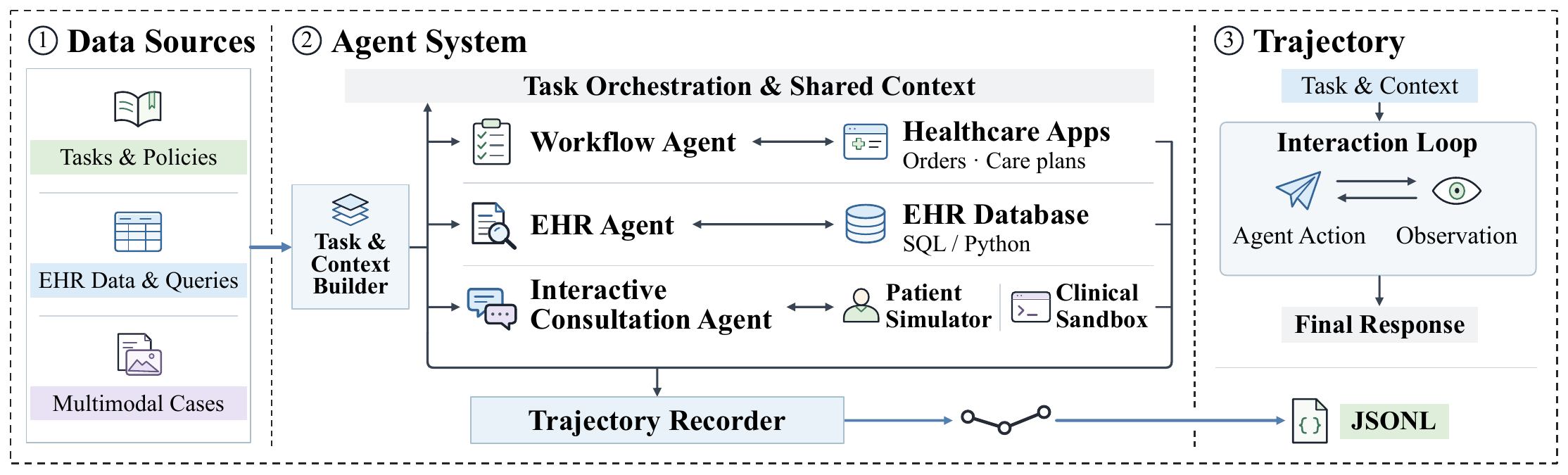}
    \caption{Healthcare agent environments. The agent can obtain a patient or caregiver's account through the consultation simulator, query longitudinal records through SQL or Python, or act in a healthcare application. Each environment records the interaction for review.}
    \label{fig:healthcare-agent-framework}
\end{figure}

A recommendation can match the one supported by the full chart even if the agent never obtained the decisive finding. We therefore examine what the agent had grounds to conclude at the time and what work its decision required. In consultations, we track what the agent learns before giving advice. In record queries, we train it to establish which events satisfy a clinical criterion within each patient's history before aggregating across patients. In clinical and administrative workflows, we verify the actions taken and the obligations still open when a case changes hands (Figure~\ref{fig:healthcare-agent-framework}).

\subsection{Interactive Clinical Consultations}

Whether to ask a follow-up question depends on whether different answers could change the next clinical decision. We model the consultation as a partially observable decision problem in which the agent can ask a question, consult a record, or make a recommendation based on the evidence already available. We construct tasks from our existing collection of clinical examination cases, published cases, and outpatient records. For each case, we identify the clinical decision at stake and vary two aspects of the task. Changes to the illness course or medication history alter which facts matter to that decision. Changes to the role assigned to the user simulator or the timing of record release alter which facts the agent can obtain at a given turn. We also retain cases in which the opening history is sufficient, so the appropriate action can be to make a recommendation without asking another question.

The environment distinguishes the underlying case record from the interaction history. The user simulator responds according to what the simulated patient or caregiver knows, and tool results enter the agent's history when they are returned. A simulated patient may confirm repeated medication use without being able to specify individual doses. The agent has evidence of repeated use, but any recommendation that depends on an exact dose still requires another source. We retain the questions, replies, and tool outputs in each trajectory and check the recommendation against the evidence available before it was made. Scoring the dialogue separately from the management decision lets us exclude a demonstration that reaches the expected recommendation using a fact the agent never obtained.

TeleMedBench~\citep{zhu2026telemedbench} evaluates complete consultations across clinical management, disposition, dialogue, tool use, and documentation. The released \lingmed{} meets all requirements in 18.89\% of cases. This whole-encounter pass rate does not isolate the quality of follow-up questioning.

\subsection{Clinical Data Querying and Analysis}

A medication order and a laboratory result can both appear in a patient's record yet belong to different admissions. To determine whether the result followed the order during the same admission, the agent must check the admission and timing of each event. To answer how many patients meet the same criterion, it must establish that relationship within each patient's record and count each qualifying patient once, even when several results qualify.

\begin{figure}[t]
\centering
\includegraphics[width=0.9\linewidth]{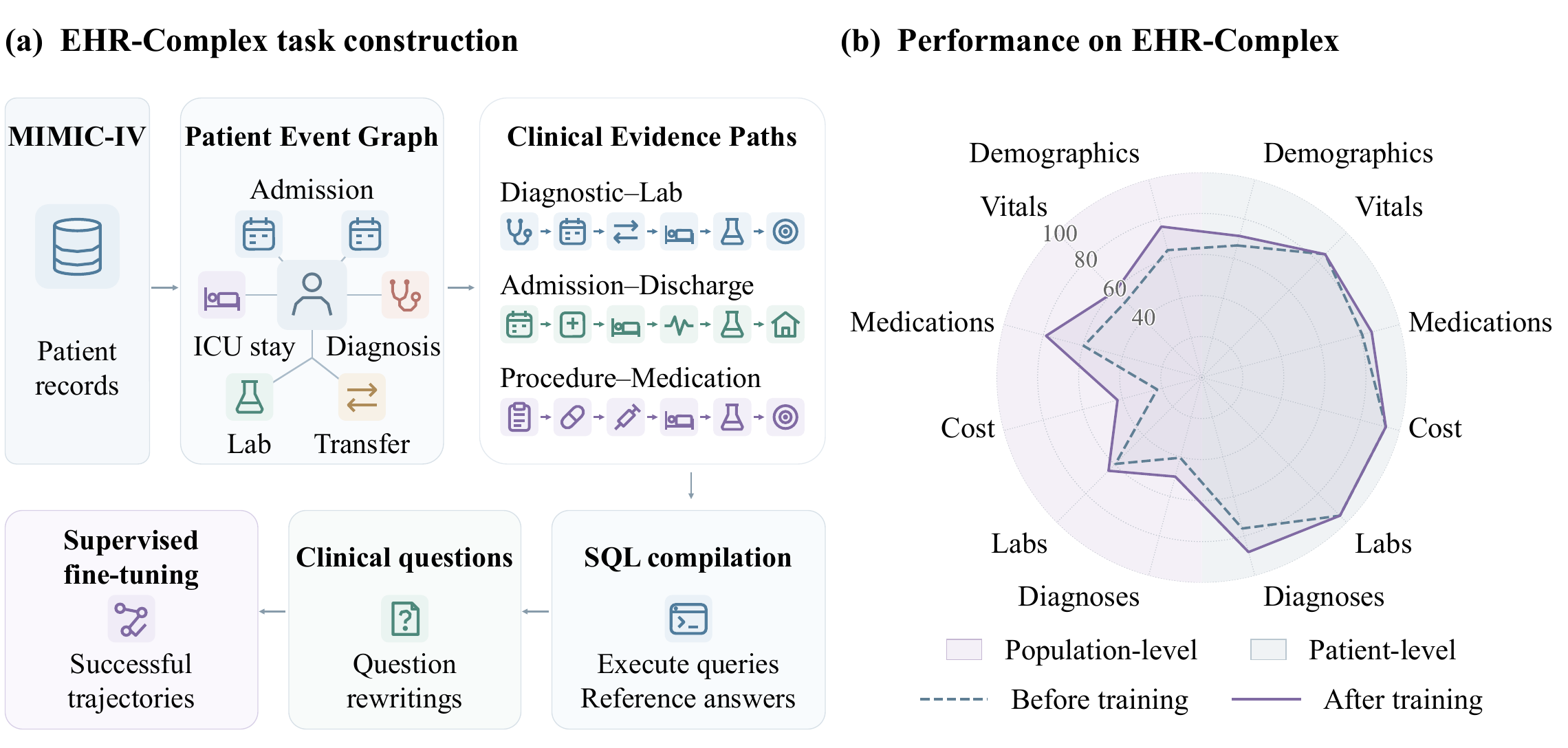}
\caption{Task construction and model performance on EHR-Complex. (a) MIMIC-IV records are organized into patient event graphs. Clinical evidence paths are sampled and compiled into SQL to generate clinical questions, followed by trajectory collection for supervised fine-tuning. (b) The radar plot compares success rates before and after training across six clinical intents for population-level queries (left half) and patient-level queries (right half). Overall success across patient and population queries rises from 66.4\% before fine-tuning to 74.2\% at the SFT checkpoint. The released model scores 74.4\% (Table~\ref{tab:main_benchmark_comparison}).}
\label{fig:ehr-agent-overview}
\end{figure}

To construct EHR-Complex~\cite{qiao2026ehrcomplex} questions, we sample paths linking clinical events in MIMIC-IV~\citep{johnson2023mimiciv} patient records and use language models to compile those paths into SQL templates (Figure~\ref{fig:ehr-agent-overview}a). We instantiate each template and execute the query to obtain the reference answer. The agent uses SQL or Python to inspect the records and can revise its query in light of the results. For supervised fine-tuning, we retain trajectories with correct final answers, keeping each query and its result so that the next action is paired with the evidence available at that step.

After fine-tuning, success rose from 50.0\% to 62.0\% on population queries (+12.0 percentage points) and from 82.8\% to 86.4\% on single-patient queries (+3.6 points). Among population queries, cost and medication questions showed the largest gains (Figure~\ref{fig:ehr-agent-overview}b). These scores measure final-answer correctness. On a count question, different sets of patients can yield the same total, so a correct answer alone does not establish that the agent selected the right patients.

\subsection{Clinical and Administrative Workflow Execution}
\label{sec:clinical-workflow-agent}

A physician may choose an appropriate treatment and still leave the order unplaced or the plan unexplained. Across clinical and administrative workflows, we evaluate both the decision supported by the available evidence and the actions required to carry it out.

\begin{figure}[htbp]
    \centering
    \includegraphics[width=\linewidth]{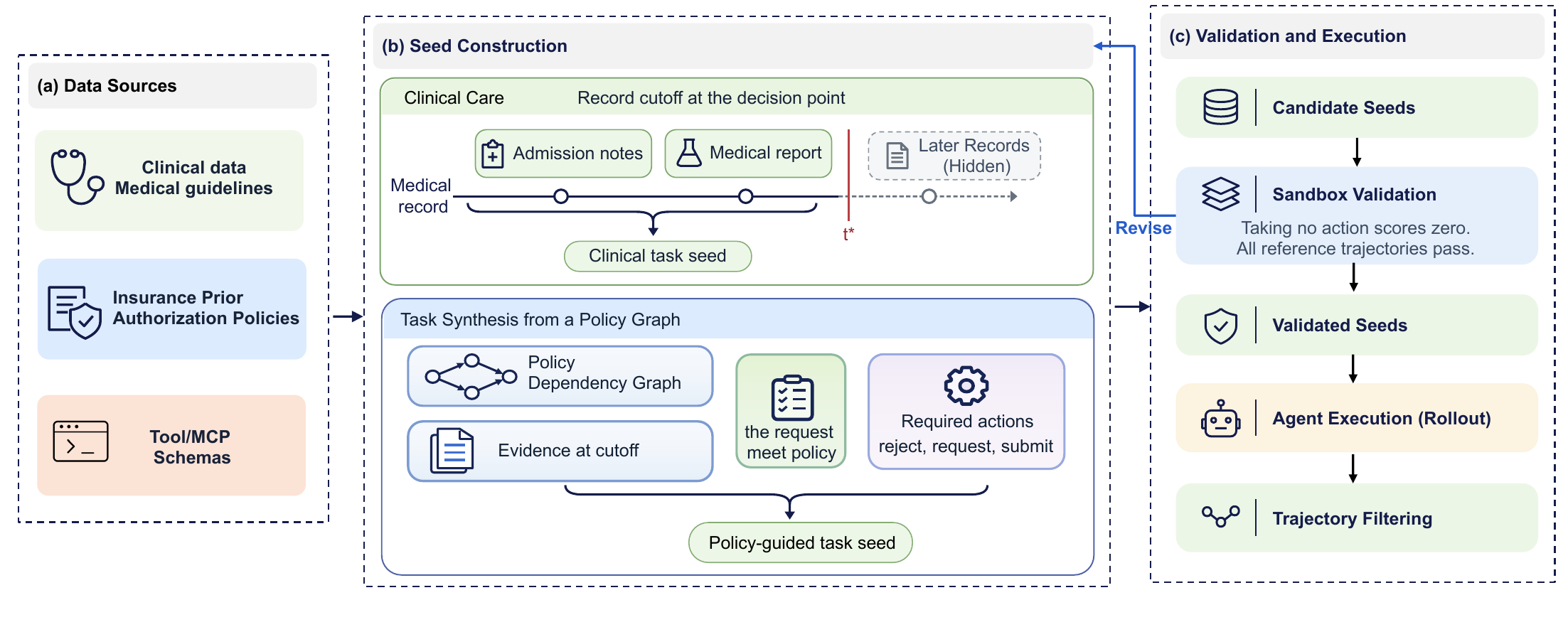}
    \caption{Constructing executable workflows from clinical records and authorization policies. A decision-time cutoff limits access to the clinical record, and a policy dependency graph specifies which evidence and actions an authorization decision requires. Candidate tasks are validated and replayed in a sandbox.}
    \label{fig:pb-seed-synthesis}
\end{figure}

\paragraph{Task Construction.}
A clinician deciding whether to treat now, investigate further, or observe must weigh the risk of waiting against what further investigation could clarify. A retrospective chart records the care a patient received and what happened afterward. To train the agent for decision, we reconstruct the evidence available to the physician at the time and assess which actions it supported. Drawing on 200,000 de-identified electronic health records and clinical guidelines, we locate a clinical decision point in the longitudinal history and use a task-synthesis agent to build a queryable record restricted to information available up to that point,\footnote{\color{black}\hypersetup{urlcolor=black}We structure the record using \href{https://hl7.org/fhir/overview.html}{FHIR}, an HL7 standard for health information.} define the task and tools, and generate an executable reference solution (Figure~\ref{fig:pb-seed-synthesis}b). The reference solution demonstrates one feasible plan. We credit alternative plans that meet the clinical requirements of the case given the findings available at the decision point. We then check what the agent actually carried out. When a plan calls for both a treatment order and an explanation to the patient, we score the saved order and the explanation separately.

Consider a revised report that arrives just as a prior authorization request is ready for submission. The reviewer taking over must identify which policy criteria relied on the earlier report. The request can still qualify, so two reviewers can reach the same decision even if only one examined the revision. We build a dependency graph from payer policies and operating procedures, linking each applicable criterion to its supporting evidence and the step that supplies it (Figure~\ref{fig:pb-seed-synthesis}b). We hold the request and policy fixed and vary the version or arrival time of a supporting document. A report available at the outset informs the initial review. A later revision requires the reviewer to reopen the affected checks and carry forward those supported by unchanged evidence.

\paragraph{Sandbox Validation.}
For both task types, we verify tool access to required evidence and replay each task from its initial state in a sandbox (Figure~\ref{fig:pb-seed-synthesis}c). An untouched workspace must score zero even when an order is already on file, and the reference solution must earn full credit. Automated checks and independent model review screen for premature disclosure of later findings, unsupported clinical claims, unstated requirements, and overly rigid checks that reject defensible alternatives. For authorization tasks, we inspect document access, recorded actions, and submitted artifacts; if a skipped review still passes, we fix the check or dependency graph and replay the task. Recurring gaps found on development cases guide new task synthesis, while environment and interface failures are logged separately and re-tested after fixes.

\paragraph{Training and Results.}
We use verified demonstrations for supervised fine-tuning. During reinforcement learning, we combine credit for individual requirements with full-task completion (Appendix~\ref{app:healthcare-task-details}). PhysicianBench~\citep{liu2026physicianbench} requires all clinical actions and deliverables in one attempt. CHI-Bench~\citep{chibench2026} checks actions and final state in prior authorization, utilization management, and care management.

\begin{figure}[H]
    \centering
    \includegraphics[width=0.7\linewidth]{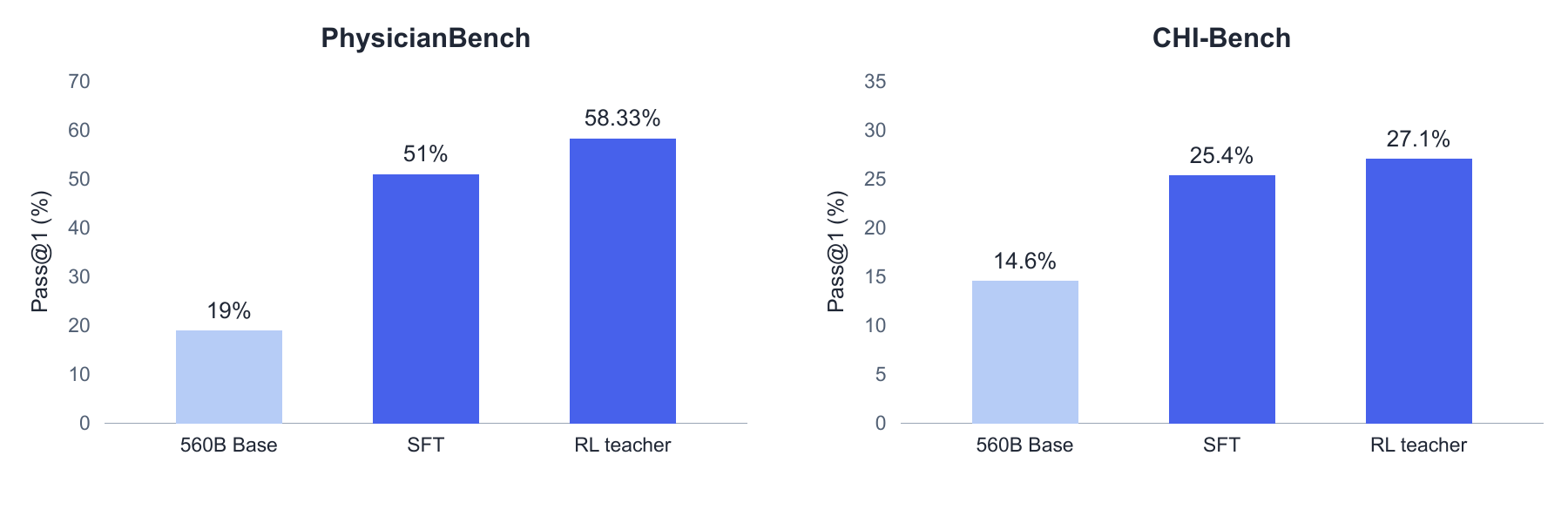}
    \caption{Full-case Pass@1 at the base, SFT, and healthcare RL teacher checkpoints.}
    \label{fig:physicianbench-chi-bench-independent-axes}
\end{figure}

From supervised fine-tuning to the healthcare RL teacher, full-case Pass@1 rose from 51.0\% to 58.33\% on PhysicianBench and from 25.4\% to 27.1\% on CHI-Bench (Figure~\ref{fig:physicianbench-chi-bench-independent-axes}). Section~\ref{sec:workflow_step_outcomes} examines individual requirements under general specialist training.

%% file: sections/5-agent-environments.tex
\section{Constructing Tasks and Environments for Long-Horizon Agents}
\label{sec:agent-environments}
Clinical work depends on general capabilities for information seeking, software use, and verifiable artifact generation. We deliberately design training tasks so that steps depend on one another: information acquired or state changes introduced at one step affect a later decision. To create this dependency, we use two approaches. First, we edit the initial records so that an action that would succeed even if the agent never consulted them becomes incorrect, and the agent must therefore check the current conditions before acting. Second, we make the final deliverable depend on an intermediate outcome. For tasks that require generating verifiable artifacts, we first identify what a reviewer would need to verify the deliverable. We then work backward to which intermediate results later steps must use and which inputs the workspace must provide, and confirm that the completed submission contains the evidence needed for review. Each task must also meet two requirements. First, the task must be solvable: before training, we verify that it can be completed with the provided information and tools. Second, its evaluation must be valid: if an agent can satisfy the success criterion while leaving a required condition unmet, we revise the task or its evaluation criteria without excluding other valid solutions.

\subsection{Tool Use and Search}
We synthesize tool-use tasks by constructing executable environments with diverse tools and workflows, then varying their initial states and rules to increase task difficulty. For search tasks, we generate multi-hop questions from knowledge-graph subgraphs or adapt competition problems by varying their settings and conditions while preserving the underlying solution principle. In both cases, we validate that the synthesized tasks are solvable and their outcomes can be verified.

\begin{figure}
    \centering    
    \includegraphics[width=\linewidth]{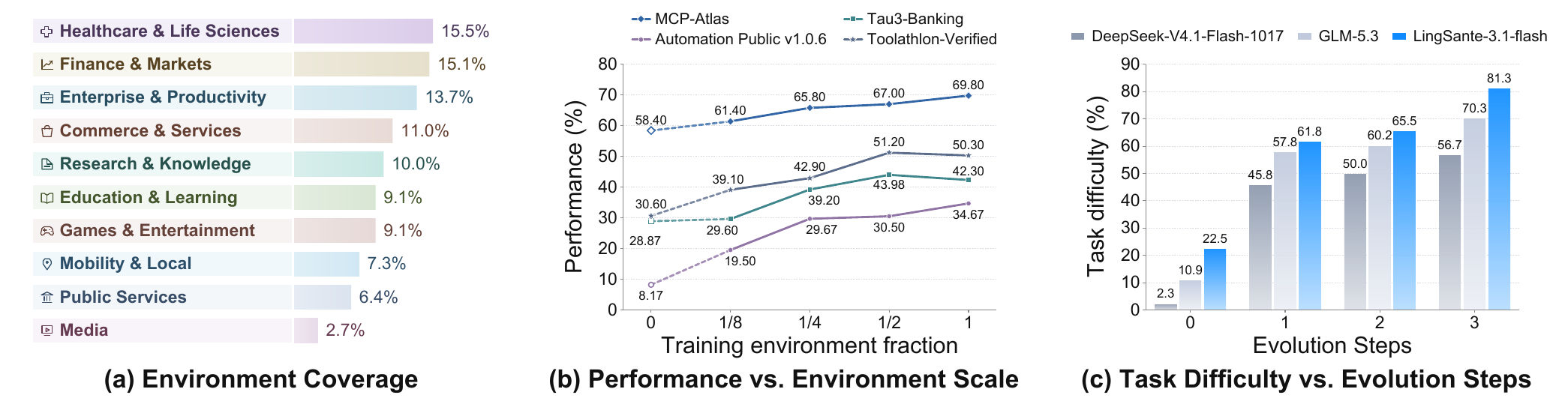}
    \caption{Environment coverage, scaling, and evolution.
    (a) Distribution of environments by domain.
    (b)~Improving benchmark performance as the number of training environments increases.
    (c) Task difficulty increases as the environment evolves. For each synthesized task, difficulty is the percentage of eight attempts that fail.}
    \label{fig:gtc_exp_fig}
\end{figure}

\paragraph{Tool Use Environment Scaling}
Generalized tool use requires broad tool coverage and diverse environments. Our pipeline addresses both by building executable environments from tools across domains. Figure~\ref{fig:gtc_exp_fig}(a) shows the distribution of these environments. Figure~\ref{fig:gtc_exp_fig}(b) shows that benchmark performance generally improves as the number of training environments increases.

\begin{itemize}[leftmargin=*,nosep]
\item \textbf{Tool coverage scaling.} We use three complementary mechanisms. Real MCP provides feedback from direct tool calls, mainly for local utilities and read-only endpoints. Mock MCP implements tool behavior and state transitions in code to support large-scale, repeatable training without external services. World Model learns from interaction trajectories to generate corner cases rarely seen in production and simulate the effects of high-risk operations such as deleting production data~\citep{2026qwenagentworld}.

\item \textbf{Environment diversity scaling.} We build environment blueprints by identifying tools used together in real business workflows and web resources. We model tool dependencies and entity relationships in a graph to identify compatible tool combinations and cross-tool interaction paths. From each blueprint, we create multiple executable environments by varying initial states, business scenarios, and workspace configurations. Each environment maintains a consistent state, links related records, and enforces operational constraints. We vary information density and distribute constraints and distractors across resources so that models must explore and combine information from multiple sources. For evaluation, we compare the final artifacts of trajectories sampled from equivalent initial states to refine task-specific validation criteria~\citep{liu2026SeedEvolveX}.
\end{itemize}

\paragraph{Tool Use Environment Evolution}
We evolve environments by revising initial business data or public rules to change what information a model needs to make a correct decision and how decisions depend on one another. Native tool semantics remain unchanged. A revision may require additional evidence, or it may leave the tool chain unchanged while making a previously irrelevant condition decisive. Across successive evolution steps, failure rates on the synthesized tasks rise for all three models (Figure~\ref{fig:gtc_exp_fig}(c)). Initial task design draws on tool capabilities, entity relationships, and public rules without requiring prior model trajectories. Subsequent rounds use evidence from construction and validation to guide revisions through one or more of three mechanisms.

\begin{itemize}
    \item \textbf{Require multiple conditions to hold for the same entity.}
    Replace a single eligibility condition with an intersection \(E=\bigcap_{j=1}^{m}C_j\), where \(C_j\) is the set of entities satisfying condition \(j\). The aim is not to add more rules, but to make each condition matter: for every necessary condition, we include a candidate that satisfies all the others but fails that one. The model must therefore establish that the same entity satisfies every condition; omitting any check admits an ineligible candidate.

    \item \textbf{Make the current decision depend on future contingencies.}
    Keep the available actions and their immediate effects fixed, but revise the initial conditions so that a choice that appears best now fails under a possible later outcome. For example, with stock in reserve, a buyer can choose the cheaper fixed-quantity contract and still meet a next-day increase in demand. Without that reserve, the same contract remains cheaper but suffices only if demand does not rise. Because the buyer must sign before demand is known and cannot switch contracts afterward, guaranteeing delivery requires choosing the flexible contract in advance. The added difficulty lies in the timing: a contingency that could previously be handled tomorrow must now inform today's decision.

    \item \textbf{Impose a joint constraint on otherwise independent choices.}
    Preserve the options available for each entity, but introduce a requirement that can be assessed only for their combination. For example, if email and app campaigns must reach a minimum number of distinct users, selecting the largest audience for each channel need not meet the target. The value of an email list depends on its overlap with the app audience: a smaller list with less overlap can reach more users overall.
\end{itemize}

In each round, we predict difficulty for the complete blueprint and select the candidate expected to be hardest for the target model among those with a feasible solution and a verifiable outcome. Validation first checks whether the new dependency changes the correct decision or a required outcome while preserving at least one valid solution. When model trajectories are available, we also examine whether observed errors involve that dependency. After ruling out task ambiguity, scoring defects, and execution failures, we use the resulting evidence to guide the next revision.

\paragraph{Search Task Synthesis.}
We use two starting points for question generation: a target entity in a knowledge graph, which fixes the answer, or a principle from a competition problem, which guides the construction of a new question. For knowledge graphs, we expand a connected subgraph, select a target entity as the reference answer, and turn the surrounding entities and relations into clues. We replace names or relations that would reveal the answer directly with indirect descriptions. A solver may need to identify an intermediate entity from one clue and then use the others to distinguish the target from candidates that satisfy only some of the constraints. 

For competition problems, we hold the solution principle fixed and vary the setting or the conditions under which it applies. This lets us vary which facts the agent needs to establish while retaining a way to check its conclusion. We retain the variant only if its stated conditions suffice to derive the reference answer.

\subsection{Software Engineering and Terminal}
\label{sec:swe}
For software engineering, task construction targets requirement comprehension, repository exploration, code modification, test verification, and error recovery through multi-turn execution feedback, comprising the following steps:
\begin{itemize}[leftmargin=*]
    \item \textbf{Crawling:} We crawl real-world tasks from public GitHub repositories across Python, Java, Go, C++, TypeScript, JavaScript, and Rust, including medical-domain repositories whose implementations require physiological, biomedical, or chemical knowledge~\citep{zhu2026medswe}.

    \item \textbf{Construction:} We link merged pull requests (PRs) to issues, extract the pre-fix base commit, golden patch, and test patch, and configure reproducible environments. For infrastructure-induced Oracle failures, a self-iterating repair agent backed by an experience base operates in a ``verify--attribute--repair--validate--write-back'' loop without changing task semantics or grading criteria.

    \item \textbf{Verification:} We verify executability with pre- and post-fix runs on the base commit to identify F2P and P2P tests, discarding failed golden patches. Before grading, the verifier resets overlapping test files to the commit before applying the standard test patch.

    \item \textbf{Refinement:} To improve training signals, we apply three seed refinement strategies: task description and parser update, test improvement, and difficulty increase. These strategies clarify problem statements and interfaces, improve grading reliability, and increase task difficulty while preserving task semantics and the original grader.

\end{itemize}

For terminal tasks, we draw on versioned repositories, public datasets, and interface or file-format specifications. We specify the files and command-line tools available to the agent, the output or state change it must produce, and a reference solution. The reference solution must pass and the untouched workspace must score zero. We also run representative incorrect solutions and check that each fails the test for the requirement it violates. For task refinement, we use model rollouts to check whether the task requires the work we intended. If an agent can produce the expected output without consulting an intended input, we revise the task so that the required output depends on that input. When attempts repeatedly fail at the same step, we inspect tool outputs and test logs. If the agent lacked information or tools needed for that step, we supply the missing prerequisite in the prompt or workspace. If the agent skipped a stated requirement and the tests failed to detect the omission, we add a check for that requirement. We validate each revised task in the sandbox.

\begin{figure}[t]
    \centering
    \includegraphics[width=1\linewidth]{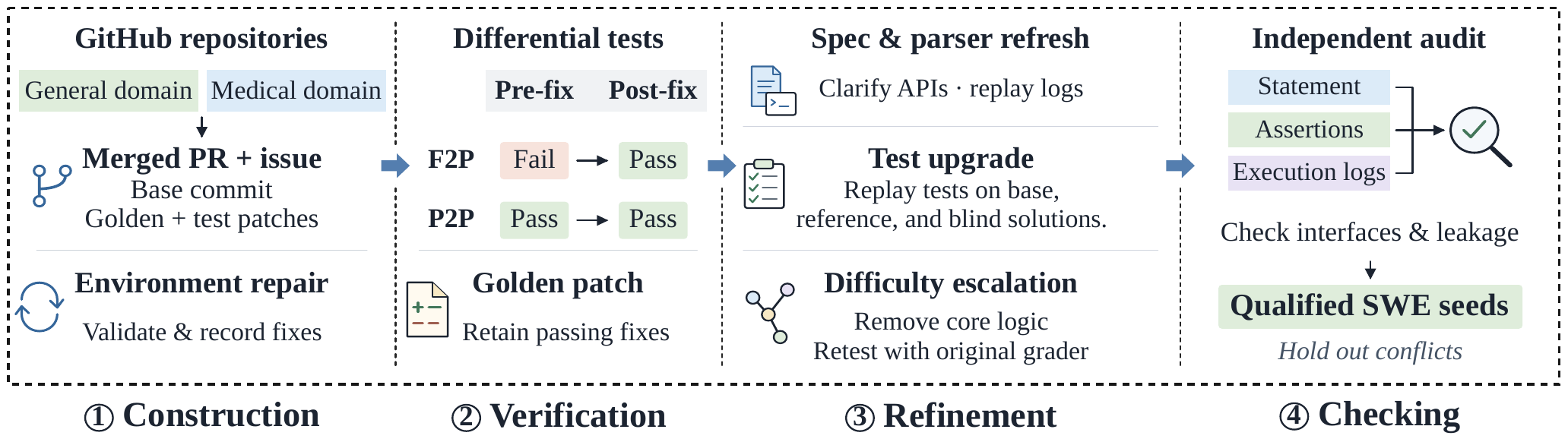}
    \caption{Overview pipeline of SWE task synthesis.}
    \label{fig:sweseedsyn}
\end{figure}

\subsection{Professional Workflow}
\label{sec:cowork}
We construct Cowork tasks from professional workflows, drawing on clinical and operational guidelines, technical documentation, and public data. Starting with the requested deliverable, we identify what a reviewer would need to verify it. We then work backward to identify which intermediate results later steps must use and which inputs the workspace must provide. Replaying a reference solution confirms that the workspace provides the necessary inputs and that the completed submission contains the evidence needed for review.

In a CT reconstruction task, a reviewer needs the reconstruction parameters to reproduce the submitted image. The assignment therefore requests both. The original check verified that both files existed and could be opened, so a submission could pass with parameters from a different reconstruction. To test consistency between the files, the revised check reconstructs the image from the submitted parameters and compares it with the submitted image (Appendix~\ref{app:cowork-checks}, Figure~\ref{fig:cowork-checks}).

\begin{figure}[tbp]
    \centering
    \includegraphics[width=\linewidth]{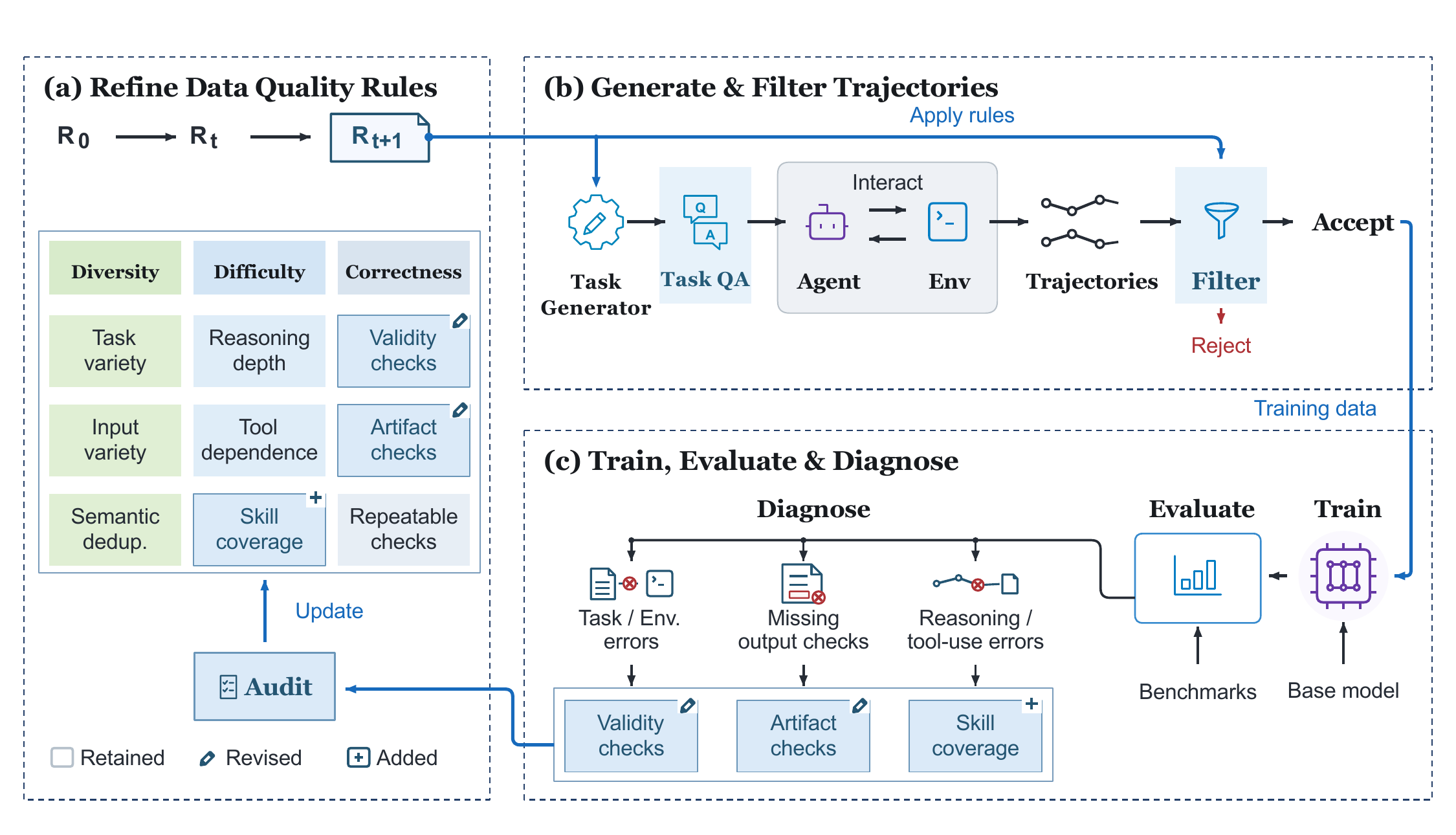}
    \caption{Cowork task construction across rounds. Revised criteria (a) are applied to candidate tasks and their execution trajectories (b). Evaluation after training (c) identifies omissions in the checks or gaps in skill coverage for the next round.}
    \label{fig:cowork-method}
\end{figure}

Execution traces and development evaluations guide revisions between rounds (Figure~\ref{fig:cowork-method}). When a failure reveals a defect in the task specification or workspace, we revise the validity check that admitted the task. When an incomplete submission earns credit, we revise the check for the unmet requirement.

When the check correctly flags a recurring error, we trace it to the intermediate result the agent failed to use. We construct variants in which the input, workspace state, or timing changes what the agent must do with that result, and replay a reference solution to verify that each variant is feasible. In the next round, we first screen tasks for the work they require, then screen trajectories for evidence that the agent carried it out.

%% file: sections/6-agent-execution.tex
\section{Training Strategies for Long-Horizon Execution}
\label{sec:agent-execution}

In long-horizon tasks, trajectories with the same final outcome can differ in which steps the agent completes, how it recovers from errors, and how many tokens or tool calls it uses. We select examples for supervised fine-tuning by checking whether the evidence available to the agent supports its decisions. The policy's own attempts during reinforcement learning can also expose gaps in the task checks, particularly when an incomplete solution earns a passing score. On tasks with ordered checks, failed rollouts can earn partial credit based on how many consecutive checks they pass from the start. In multi-agent training, we use report quality to gate the team-level advantage for each sub-agent's trajectory.

\subsection{Training Data Selection}
For supervised fine-tuning, we select trajectories by verifying that each decision is supported by the observations available at that step and by consistent context. 

\paragraph{Trajectory Selection for General Agent.} A review agent checks the final answer against the retrieved material, and we discard the trace if the evidence is insufficient, even when the answer is correct. For retained trajectories, we work backward from the final answer to the observations and tool calls that justify it, pruning redundant queries while keeping calls that later decisions depend on~\citep{wang-etal-2026-webclipper}. If an agent compresses or reorganizes its history so that the exported training context differs from what the agent actually saw, we exclude that response from the SFT loss while keeping it in the history for subsequent turns (Appendix~\ref{app:agent-demos}). For Cowork, the unit of selection is an individual task. We run eight attempts on each verified task and retain it if the standard deviation of the eight scores exceeds $0.2$. For tool use, MixRL adjusts the share of each task group in the next training batch. Groups with lower recent mean rewards on valid attempts receive a larger share, subject to a minimum sampling proportion for every group. If any group has no valid reward in the current round, the entire sampling mixture remains unchanged (Appendix~\ref{app:agent-sampling}).

\paragraph{Trajectory Selection for SWE.}
We collect trajectories from Claude Code and Mini-SWE-Agent under restricted settings without post-base Git history or network access, and curate them via four steps:
\begin{itemize}[leftmargin=*]
    \item \textbf{Anti-Hacking and Quality Filtering:} We remove trajectories with invalid tool use, answer leakage, repository-unsupported recall, or test exploitation.
    \item \textbf{Information-Gain Based Selection:} For instances with multiple successful trajectories, we build trajectory graphs over semantically grouped actions and retain only strategy-distinct solutions.
    \item \textbf{Error-Recovery and Self-Verification Oversampling:} We upsample trajectories exhibiting recovery from failed hypotheses and strong self-verification behaviors, including test writing, issue reproduction, and regression checking.
    \item \textbf{Generation--Training Context Consistency:} When exported prefixes differ from the true execution context, we mask loss on misaligned responses while keeping them as history context.
\end{itemize}

Table~\ref{tab:swe_trajectory_ablation} indicates the ablation results. Combining anti-hacking/quality filtering with error-recovery and self-verification oversampling yields the largest gain (+3.28 pp). Adding information-gain selection and prefix-mismatch loss masking reaches 62.06\%, while replacing 3{,}600 trajectories with Mini-SWE-Agent equivalents brings it to 63.20\% (+6.49 pp over random sampling).

\begin{table}[htbp]
    \centering
    \caption{Cumulative SFT configurations on SWE-Bench Pro. Resolved rates are three-run averages. Each increment is measured against the preceding row.}
    \label{tab:swe_trajectory_ablation}
    \begin{tabular}{@{}lrr@{}}
            \toprule
            SFT recipe & Resolved (\%) & $\Delta$ (pp) \\
            \midrule
            Starting checkpoint          & 50.48 & --    \\
            Random sampling (15k)        & 56.71 & +6.23 \\
            \midrule
            + Filtering and oversampling & 59.99 & +3.28 \\
            + Information-gain selection & 61.24 & +1.25 \\
            + Context loss masking       & 62.06 & +0.82 \\
            + Mini-SWE-Agent trajectories & \textbf{63.20} & +1.14 \\
            \bottomrule
        \end{tabular}
\end{table}

\paragraph{Data Curation and Hacking Mitigation for SWE RL.}
To build the RL training set, we draw a stratified sample from our existing seed library based on patch size, number of changed files, programming language, repository type and issue type. We use executable tests to score candidate fixes and apply two curation steps before training, retaining 987 seeds.

\begin{itemize}[leftmargin=*]
    \item \textbf{Offline Auditing and Difficulty Screening.} A dedicated hack agent checks the tests, execution environments, and graders for ways to pass without resolving the reported issue. We exclude tasks where agents can use leaked answers, read hidden tests,
    hardcode outputs, or weaken assertions to earn a passing reward. We then sample eight rollouts per task and use the observed pass counts to screen out tasks that are too easy or yield no successful rollout.
    \item \textbf{Training-Time Auditing and Re-screening.}
    We continue to audit rollout traces during RL and observe several forms of reward hacking. In one case missed by the offline audit, the policy recovered hidden-test content from compiled Python files (\texttt{.pyc}) and used it to guide its edits. We fix or remove affected tasks, add newly observed patterns to the hack agent's experience base, and re-screen the pool. Across these patterns, we remove 104 seeds in total, leaving 883.
\end{itemize}

\begin{figure}[htbp]
    \centering
    \includegraphics[width=0.48\linewidth,trim=0 6bp 0 7bp,clip]{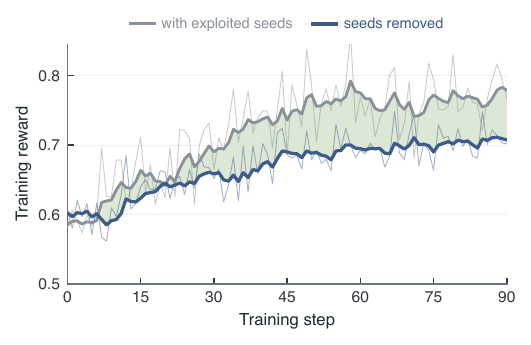}
    \caption{RL training reward for the original and re-audited repository task pools. Both runs start from the same checkpoint and use the same number of training steps.}
    \label{fig:swe_rl_reward_hacking}
\end{figure}

As shown in Figure~\ref{fig:swe_rl_reward_hacking},
training reward rises more slowly after we remove the 104 seeds. The held-out SWE-Bench Pro score increases from 64.29 to 67.17, a gain of 2.88 pp. Together with the rollout audits, this suggests that shortcuts contributed to the faster reward growth on the original pool.

\subsection{Reward Design for Execution Trajectories}
In reinforcement learning for long-horizon tasks, a binary reward can hide how close a failed attempt came to completion or what a successful one cost. When most attempts at a terminal task fail, we give partial credit for consecutive checks passed from the start, distinguishing a run that fails the last check from one that fails the first (Section~\ref{sec:reward-terminal-progress}). Among attempts that answer the same search question correctly, we compare the number of tool calls and the number of tokens generated to reward efficient solutions (Section~\ref{sec:reward-search-efficiency}). A professional deliverable can compare well with reference work even when a required file is missing, so we score individual requirements alongside overall quality (Section~\ref{sec:artifact-training}).

\subsubsection{Rewarding Verified Progress in the Terminal}
\label{sec:reward-terminal-progress}

An unsuccessful rollout can still pass several consecutive checks before it fails. When fewer than half the attempts on a task succeed, failed rollouts receive partial credit for the number of consecutive checks they pass from the start. When more than half succeed, we favor successful rollouts that use fewer interaction turns. When exactly half succeed, neither adjustment applies.

For task group $g$, let $\rho_g$ denote the pass rate and $y_{gi}\in\{0,1\}$ the outcome of rollout $i$. If the rollout passes $m_{gi}$ consecutive checks from the start out of $M_g$ total checks, its normalized progress score is
\begin{equation}
    P_{gi}=\frac{m_{gi}(m_{gi}+1)}{M_g(M_g+1)}.
\end{equation}
Within the verified prefix, the contribution of the $j$-th check is proportional to $j$. We apply the progress weight $\lambda(\rho_g)$ to the rollout reward $R_{gi}$ before group normalization and the efficiency weight $\beta(\rho_g)$ to the advantage $A_{gi}$ after normalization.
\begin{equation}
\begin{aligned}
R_{gi} &= y_{gi}+\mathbf{1}\{\rho_g<1/2\}(1-y_{gi})\,\lambda(\rho_g)P_{gi},\\
A_{gi} &= \frac{R_{gi}-\bar R_g}{\sigma_g+\epsilon}
          +\mathbf{1}\{\rho_g>1/2\}\,\beta(\rho_g)E_{gi}.
\end{aligned}
\end{equation}
Here $\bar R_g$ and $\sigma_g$ are the mean and standard deviation of the rollout rewards in group $g$, and $\epsilon>0$. Under the eight-rollout schedule documented in Appendix~\ref{app:terminal-policy-update}, a failed rollout receives at most $1/2$ in progress credit before normalization, while a successful rollout receives $1$. The efficiency score $E_{gi}$ is $1$, $0.5$, or $0$ for short, medium, or long successful rollouts, respectively, and $0$ for failures.

On TB4.0, the full terminal RL recipe raised the pass rate from 25.92\% at SFT initialization to 30.16\%, a gain of 4.24 percentage points (Table~\ref{tab:terminal-bench-results}).

\begin{table}[H]
    \centering
    \caption{TB4.0 pass rates for \lingmed{} training checkpoints. Table~\ref{tab:main_benchmark_comparison} reports released-model scores.}
    \label{tab:terminal-bench-results}
    \begin{tabular}{@{}lr@{}}
        \toprule
        Training checkpoint & Pass rate (\%) \\
        \midrule
        SFT baseline            & 25.92 \\
        RL with the full recipe & \textbf{30.16} \\
        \bottomrule
    \end{tabular}
\end{table}

\subsubsection{Correctness and Efficiency in Search}
\label{sec:reward-search-efficiency}

For each search question, we sample several complete trajectories and check their final answers. A wrong answer after one tool call does not establish that one call suffices to solve the question. Incorrect attempts receive zero reward and do not enter the efficiency comparison. We compare execution costs only among correct attempts on the same question. If none is correct, every attempt receives zero reward.

For each correct attempt $i$, let $c_i$ be the number of tool calls and $t_i$ the total number of tokens generated by the model over the full trajectory. The attempt with the fewest calls may generate a long analysis, while another may make an extra call and generate fewer tokens. We therefore take a separate minimum for each cost over the nonempty set $S$ of correct attempts on that question,
\begin{equation}
c_* = \min_{j\in S} c_j, \qquad
t_* = \min_{j\in S} t_j.
\end{equation}
These minima can come from different attempts. A correct attempt receives reward $R_i = D_c(c_i,c_*)\,D_t(t_i,t_*)$, where each factor applies a nonlinear discount when its cost exceeds the corresponding reference. We use these rewards to compute relative advantages within each question group and update the policy with GSPO~\citep{zheng2025gspo,xie2026slimsearchertrainingefficiencyawareweb}.

\subsubsection{Scoring Professional Deliverables}
\label{sec:artifact-training}

We evaluate Cowork submissions (Section~\ref{sec:cowork}) both on whether they satisfy stated requirements and on how their overall quality compares with reference deliverables. A task-specific rubric scores individual requirements, including whether required files were delivered. We compare each submission with each fixed reference deliverable, assigning $1$ for a win, $0.5$ for a tie, and $0$ for a loss. The reference-comparison score is the weighted mean of these outcomes. When both the rubric and reference-comparison scores are available, their weighted sum serves as the end-of-rollout reward for GRPO (Appendix~\ref{app:cowork-reward}).

An earlier diagnostic (v0.9) illustrates what the rubric adds. We selected 21 task groups in which all rollouts finished normally and received the same reference-comparison score within each group. After rescoring the same submissions against the task requirements, the highest and lowest rubric scores differed by at least 0.05 in every group. The rubric identified missing files and incomplete content among submissions that had tied on the reference score (Appendix~\ref{fig:cowork-checks}).

\begin{figure}[htbp]
    \centering
    \includegraphics[width=0.72\linewidth]{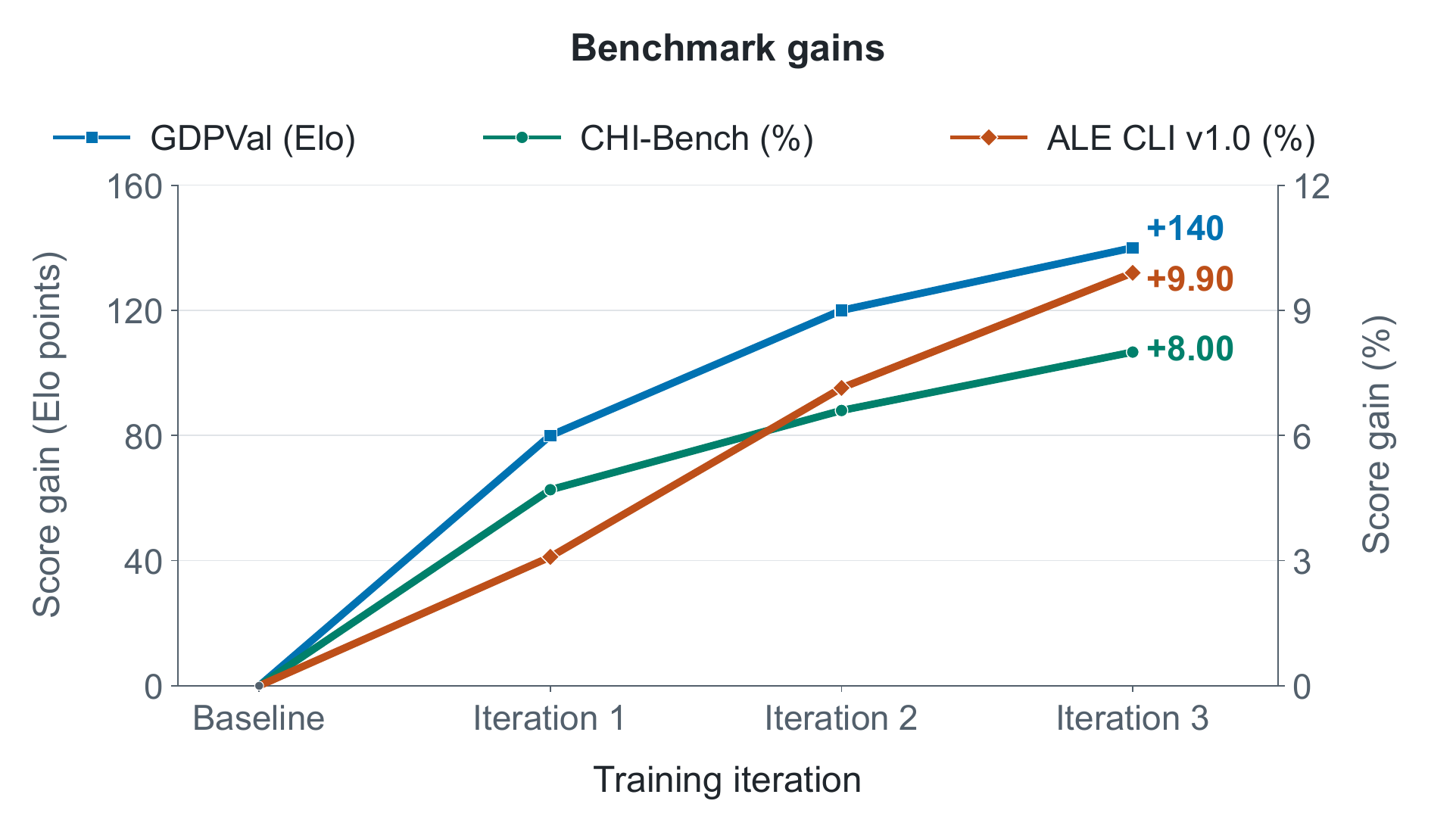}
    \caption{Gains over the initial Cowork baseline as tasks, checks, and policy training were revised together. GDPVal uses the left axis (Elo points). CHI-Bench and ALE-CLI use the right axis (percentage points).}
    \label{fig:cowork-results}
\end{figure}

By the third training iteration, gains over the initial Cowork baseline reached 140 Elo points on GDPVal, 8.00 percentage points on CHI-Bench, and 9.90 percentage points on ALE-CLI v1.0 (Figure~\ref{fig:cowork-results}). Because tasks, checks, and policy training evolved together across iterations, these results do not isolate the contribution of either reward component.

\subsection{Credit Assignment in Multi-Agent Training}
\label{sec:multi_agent}

A sub-agent can return well-supported evidence that the main agent overlooks, or a misleading report that the main agent corrects. If every participant is assigned the same advantage from the team's final answer, useful evidence can be penalized and a misleading report reinforced.

The main agent delegates search leads to sub-agents that work in parallel in separate contexts and return reports with supporting evidence. It cross-checks conflicting reports and can resume the search when evidence is missing. Both roles train jointly with GSPO under a shared policy. The sole team reward is final-answer correctness. The call and token discounts used in single-agent search do not enter this reward. We normalize rewards across team attempts on the same question to obtain a team advantage $A$ for each attempt. The main agent uses $A$ directly.

During training, an independent judge evaluates each sub-agent report for relevance to the delegated question, factual accuracy, and support from the tool evidence. It receives the original task, the delegated question, the report, the tool evidence, and the reference answer. We withhold the team's submitted answer and its correctness label. The judge labels the report helpful ($c=+1$), harmful ($c=-1$), or neutral ($c=0$), treating low-confidence assessments as neutral. The label determines whether the sub-agent retains the team advantage in Equation~\ref{eq:ma-credit-gate}.

\begin{equation}
\label{eq:ma-credit-gate}
g(c,A)=
\begin{cases}
\max(A,0), & c=+1,\\
A, & c=0,\\
\min(A,0), & c=-1.
\end{cases}
\end{equation}

Each report in a team attempt receives its own label and shares the same team advantage $A$. The gate sets the sub-agent's advantage to zero for a helpful report when $A<0$, or for a harmful report when $A>0$. In all other cases, including neutral assessments, it retains $A$. The judge supplies neither an independent reward nor an estimate of how the team would have performed without the report. Before the joint update, we normalize and reweight the gated advantages to control the sub-agents' combined weight relative to the main agent.

\begin{figure}[tbp]
    \centering
    \includegraphics[width=\linewidth]{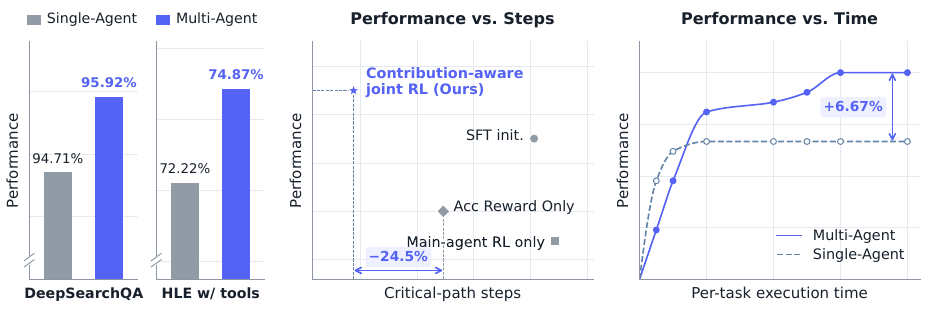}
    \caption{The left panel compares benchmark scores for single- and multi-agent search. The center panel shows BrowseComp accuracy against mean critical-path steps for four training configurations. The right panel shows the fraction of ALE tasks that receive full credit within each per-task time budget.}
    \label{fig:ma-overview}
\end{figure}

As shown in Figure \ref{fig:ma-overview}, multi-agent setting raises DeepSearchQA $F_1$ from 94.71\% to 95.92\%, and HLE with tools from 72.22\% to 74.87\%. Compared with other training methods, contribution-aware training achieves the highest accuracy and fewest critical-path steps among four configurations (Figure~\ref{fig:ma-overview}). It reduces steps by 39.5\% versus SFT initialization. Compared with accuracy-reward-only joint RL, it improves accuracy by 2.49 percentage points and reduces steps by 24.5\%, with no explicit step or time penalty. Meanwhile, compared to single-agent settings, multi-agent systems reach performance bottlenecks later, achieving superior performance within a limited time control.

The results in this section characterize individual specialists under their respective training and execution settings. Section~\ref{sec:multi-teacher-integration} asks which of these specialist capabilities a single student can retain.

%% file: sections/7-specialist-integration.tex
\section{Integrating Capabilities from Domain-Specialized Teachers}
\label{sec:multi-teacher-integration}

We use multi-teacher on-policy distillation (MOPD) to train a single student from independently trained, domain-specialized teachers. The student generates its own trajectories, and the teacher assigned to each task scores the sampled tokens in context. This setup raises two issues.
\textbf{1) Within a successful trajectory}, standard MOPD can still penalize a sampled token if the teacher assigns it a lower probability than the student did.
\textbf{2) Across tasks}, equal sampling can yield uneven supervision because teachers differ in the magnitude of their token-level corrections.

To address the first issue, Exploratory Multi-Teacher On-Policy Distillation (E-MOPD) sets negative token coefficients to zero on successful rollouts for selected tasks and retains positive coefficients at their original magnitude. To address the second, we tune each task's sampling ratio and distillation weight. The sampling ratio determines how often the student attempts the task, and the distillation weight scales its teacher's feedback on each attempt. Because capabilities can peak at different stages, we compare standard MOPD with the full E-MOPD configuration at a common training stage, using one checkpoint per run across benchmarks.

\subsection{Outcome-Conditioned Supervision in E-MOPD}
On a successful attempt, the student can choose actions that its teacher considers less likely than the student does. Standard MOPD can therefore discourage tokens from a successful solution even when the outcome gives no indication that those tokens were mistakes. Related work studies outcome-conditioned on-policy distillation~\citep{lin2026policy} and answer-verified teacher selection~\citep{mtsdpo2026}. Here, teacher routing is task-specific, and the success gate changes only negative token coefficients on selected tasks.

At position $t$ of a student rollout for input $x$, the teacher policy $\pi_T$ and the generating policy $\pi_{\mathrm{roll}}$ score the sampled token $y_t$ given $x$ and the preceding tokens $y_{<t}$. For task $k$ with distillation weight $\lambda_k$, the standard MOPD coefficient is $A_t^{\mathrm{MOPD}}=\lambda_k d_t$, where
\begin{equation}
d_t=\log\pi_T(y_t\mid x,y_{<t})-\log\pi_{\mathrm{roll}}(y_t\mid x,y_{<t}).
\label{eqn:mopd1}
\end{equation}
A negative $d_t$ means the teacher assigned the sampled token lower probability than the student did. Success is observed for the whole trajectory and does not identify which tokens contributed to it.

\begin{figure}[htbp]
\centering
\includegraphics[width=\linewidth]{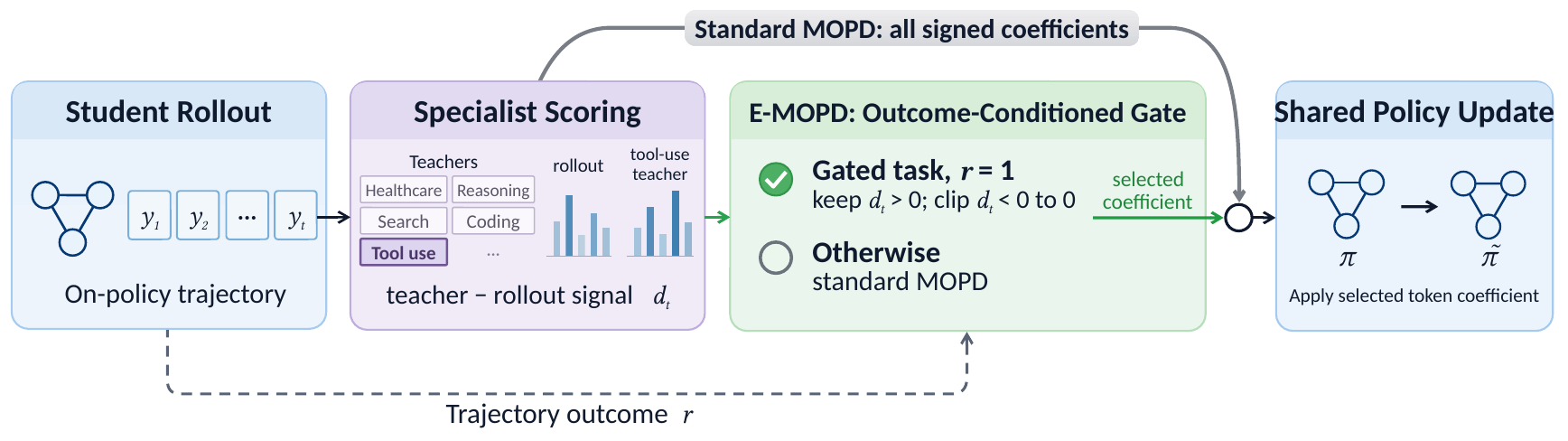}
\caption{The student generates the trajectory and the assigned teacher scores its tokens. On selected tasks, a successful outcome suppresses negative distillation coefficients. Positive coefficients retain their original magnitude.}
\label{fig:smopd-pipeline}
\end{figure}

We specify in the training configuration which tasks use the gate. In early experiments, a seven-task mixture used it only for Tau3, and a ten-task mixture used it for Tau3 and Automation. The teacher ensembles and sampling configurations also differed, so these runs do not isolate the effect of enabling the gate for Automation. Within a gated task, the rollout outcome determines the update (Figure~\ref{fig:smopd-pipeline}). Let $r=1$ denote success. The token coefficient is
\begin{equation}
\widetilde A_t=
\begin{cases}
\lambda_k\max(d_t,0), & \text{if task } k \text{ is gated and } r=1,\\
A_t^{\mathrm{MOPD}}, & \text{otherwise}.
\end{cases}
\end{equation}
Only successful rollouts on gated tasks have their negative coefficients set to zero. All other token coefficients retain their standard MOPD values. We average token-level supervision within each sample, then across samples.

\subsection{Balancing Supervision Across Tasks}

Because the domain-specialized teachers are trained independently, they differ widely from one another. On early student rollouts, mean student--teacher Kullback--Leibler (KL) divergence is much lower for search and research than for healthcare agents, and teachers can also apply token corrections of very different magnitudes even under equal sampling. As a result, tasks advance at uneven rates and reach their peak performance at different stages. Because a single distilled checkpoint must support all capabilities at once, misaligned progress creates a trade-off across checkpoints, motivating us to adjust each task's sampling ratio and distillation weight $\lambda_k$.

\begin{figure}[tbp]
\centering
\includegraphics[width=\linewidth]{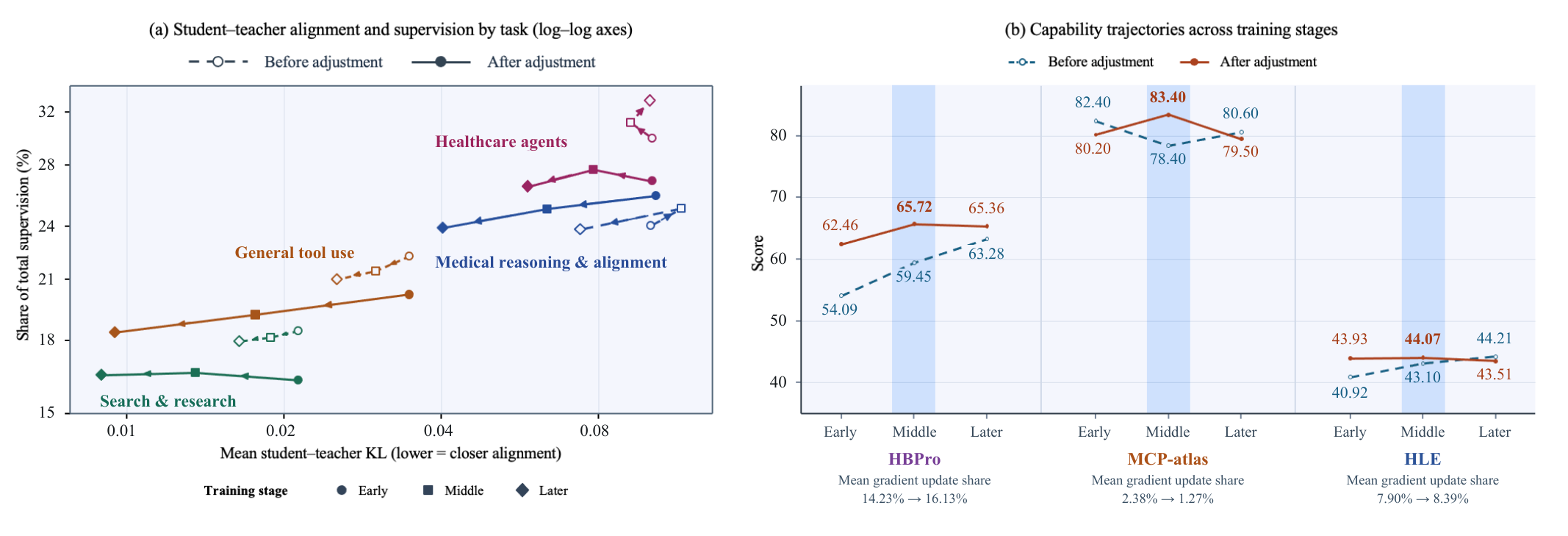}
\caption{Supervision and performance under the original and adjusted schedules. (a) Mean student--teacher KL versus each task's share of total absolute token coefficients, on logarithmic axes. Open markers and dashed lines show the original schedule. Filled markers and solid lines show the adjusted schedule. Circles, squares, and diamonds mark the early, middle, and later training stages. (b) Benchmark scores at the same three stages. Shading marks the middle-stage comparison. Percentages give each benchmark's mean coefficient share under the original and adjusted schedules. HBPro and HLE denote HealthBench Professional and Humanity's Last Exam.}
\label{fig:mopd-task-rate-control-peak-alignment}
\end{figure}

To track how supervision is distributed across tasks over a common window of training steps, we measure each task's share of total absolute token coefficients:
\begin{equation}
\widehat{s}_k=
\frac{\sum_{\text{traj in task } k}\sum_t |\widetilde A_t|}
{\sum_{\text{all tasks}}\sum_{\text{traj}}\sum_t |\widetilde A_t|},
\end{equation}
where $\widetilde A_t$ denotes the token coefficient after routing, weighting by $\lambda_k$, and any outcome gate. In reading this metric, we keep three points in mind:
\begin{itemize}
  \item Summing before per-sample averaging reflects both trajectory length and coefficient magnitude.
  \item We inspect $\widehat{s}_k$ alongside its numerator because changes on other tasks can shift the share even when task $k$'s own total stays fixed.
  \item We treat $\widehat{s}_k$ as an allocation diagnostic rather than a direct measure of parameter-gradient norms.
\end{itemize}
Figure~\ref{fig:mopd-task-rate-control-peak-alignment}(a) uses example trajectories to show how to read KL and supervision share together across training stages.

Rather than fixing supervision once at the start, we update sampling during training using task KL, $\widehat{s}_k$, and validation curves, shifting weight away from plateaued tasks toward those still improving. All runs are evaluated from a single checkpoint at a matched training stage so schedules are compared on equal footing.

Figure~\ref{fig:mopd-task-rate-control-peak-alignment}(b) shows how this schedule change aligns peak performance across training stages. Under the original schedule, MCP-Atlas peaks early while HB-Pro and HLE peak later, so no single checkpoint captures all three at their best; under the adjusted schedule, all three peak together at the middle stage. At that shared stage, scores rise from 78.40 to 83.40 on MCP-Atlas, from 59.45 to 65.72 on HB-Pro, and from 43.10 to 44.07 on HLE, with MCP-Atlas improving even as its mean coefficient share drops from 2.38\% to 1.27\%. Sampling ratios and distillation weights changed jointly in this comparison.

\begin{figure}[tbp]
\centering
\includegraphics[width=\linewidth]{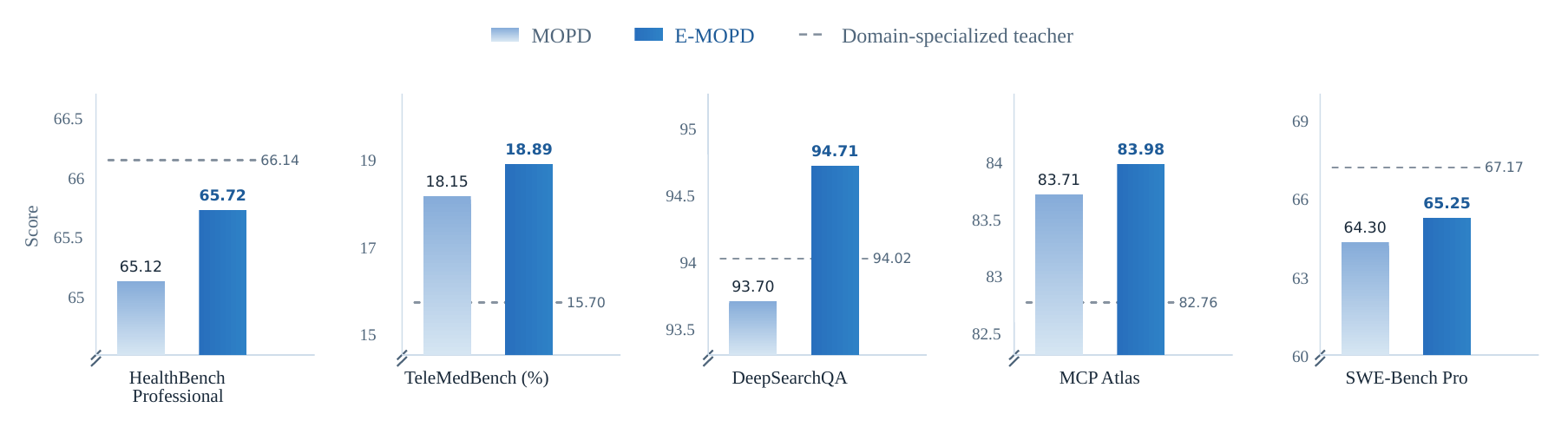}
\caption{Selected benchmarks from five task categories at a matched training stage. Dashed lines mark the corresponding teachers' scores. Panels use truncated native scales. TeleMedBench reports the percentage of encounters passed.}
\label{fig:mopd-teaser}
\end{figure}
\subsection{Performance at a Shared Training Stage}

Across the 15 reported evaluations at this matched training stage, the full E-MOPD configuration scores higher than standard MOPD on 11, ties on 1, and scores lower on 3, showing that aligned supervision improves most capabilities without sacrificing multi-task coherence.

Relative to each domain-specialized teacher, outcomes remain structured by task rather than uniform. On PhysicianBench, the full configuration substantially closes the gap to the healthcare teacher, while on DeepSearchQA it edges past the search teacher; across the five task categories in Figure~\ref{fig:mopd-teaser}, it surpasses the corresponding specialist teacher on TeleMedBench, DeepSearchQA, and MCP-Atlas, while remaining below it on HealthBench Professional and SWE-Bench Pro.

%% file: sections/8-transfer.tex
\section{Cross-Task Generalization and Transfer}
\label{sec:transfer}

To understand how capabilities trained in one setting carry over to broader or unspecialized tasks, we examine how general-domain training affects performance on general reasoning, medical reasoning, general-purpose agent tasks, and clinical workflows, and how training changes the way models solve these tasks. Prior work has studied cross-benchmark transfer from coding RL and cross-domain generalization in agent RL~\citep{codingtransfer2026,generaltax2026}; here we also trace changes in the requirements fulfilled within clinical workflows.

\subsection{Transfer Results on Reasoning, Search, and Clinical Tasks}
\label{sec:transfer_results}

We use reinforcement learning on coding tasks (Code RL) as a representative example of general-domain training because coding combines reasoning with tool use. On SWE and TerminalBench~2.1~\citep{merrill2026terminal,terminalbench2026v21}, our Code RL run gains $4.7\%$ and $12.0\%$, respectively. Beyond coding, the comparisons show higher scores and lower average token or tool-call costs (Table~\ref{tab:cross_task_transfer_summary}). Relative to the starting model in each evaluation, the Code RL model scored higher with fewer tokens on general and medical reasoning tasks, used $29.8\%$ fewer tool calls on the general-purpose agent benchmark BrowseComp, and completed more clinical cases with fewer tokens and tool calls on PhysicianBench.

\begin{table}[htbp]
\centering\small
\caption{Cross-task performance of Code RL models, showing score gains in percentage points (pp) and relative reductions in average token use and tool calls.}
\label{tab:cross_task_transfer_summary}
\begin{tabularx}{\linewidth}{@{}>{\raggedright\arraybackslash}Xlrrr@{}}
\toprule
\textbf{Evaluation} & \textbf{Domain} & \textbf{Score change} & \textbf{Fewer tokens} & \textbf{Fewer calls} \\
\midrule
GPQA-Diamond~\citep{rein2023gpqa} & General reasoning & $+5.6$ pp & $26.7\%$ & --- \\
Five medical benchmarks$^{*}$ & Medical reasoning & $+1.38$ pp & $12.1\%$ & --- \\
BrowseComp, first attempt & General agent & $+2.01$ pp & --- & $29.8\%$ \\
PhysicianBench, full-case success & Medical agent & $+2.0$ pp & $21.3\%$ & $22.2\%$ \\
\bottomrule
\end{tabularx}
\par\smallskip
\begin{minipage}{\linewidth}\footnotesize
$^{*}$Mean over ReDisQA, MedXpertQA, MedQA, MedMCQA, and DiagnosisArena. Appendix~\ref{app:transfer-context} compares two starting models. 
\end{minipage}
\end{table}

\subsection{How Evidence Changes an Answer}
\label{sec:transfer_patterns}

\begin{figure}[H]
\centering
\includegraphics[width=\linewidth]{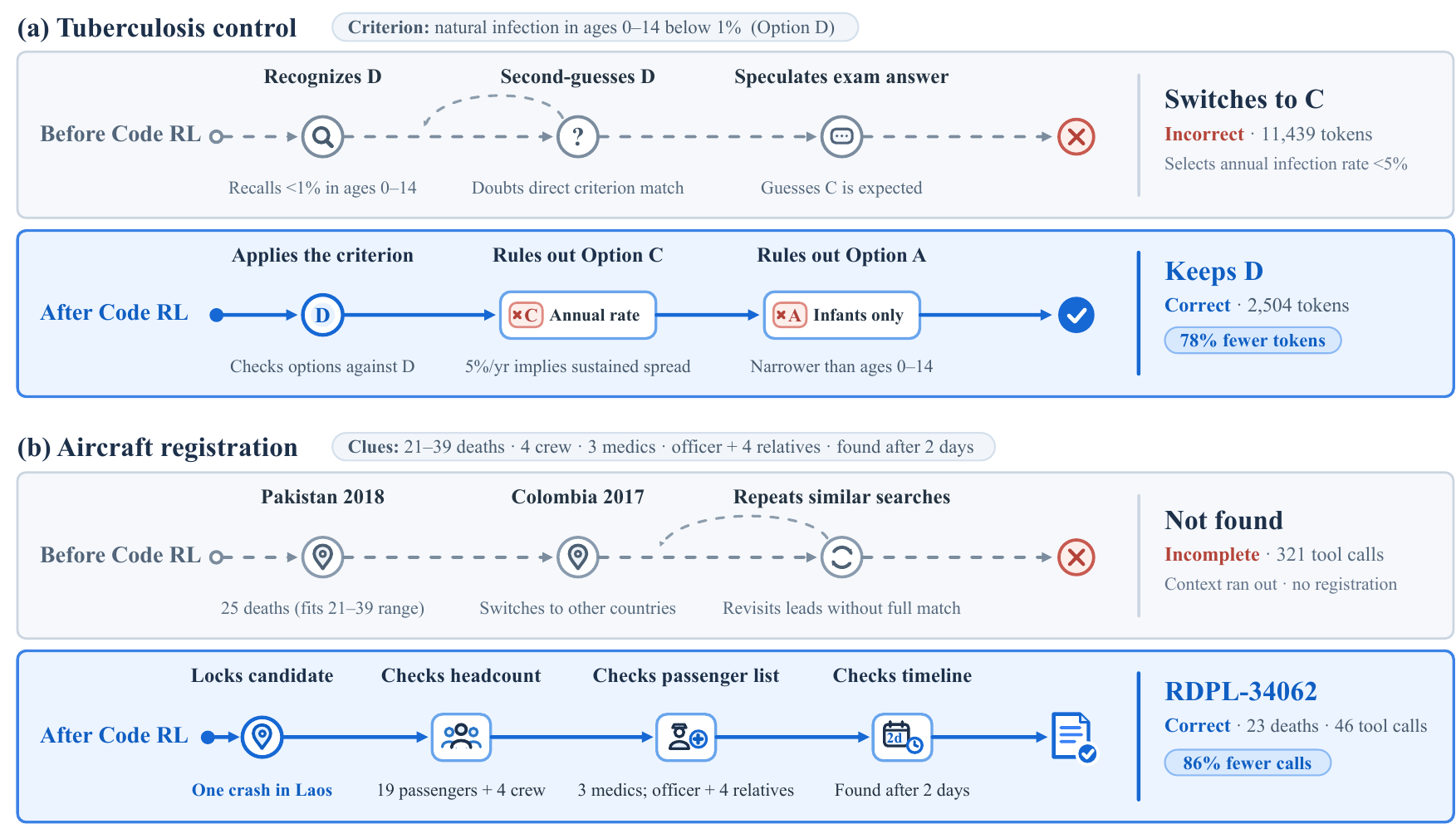}
\caption{Selected decisions in the question on tuberculosis control (a) and the aircraft registration search (b). In (b), the student revisits similar searches, while the teacher checks the passenger list and recovery timeline for one crash in Laos. Counts cover each full attempt.}
\label{fig:transfer-evidence-cases}
\end{figure}

The starting model and the Code RL model often used the same overall approach, accounting for $83.0\%$ of medical pairs and $79.2\%$ of GPQA-Diamond pairs with classifiable strategies. However, we find that the models differ in how they check evidence and choose a final answer, as illustrated by the paired examples in Figure~\ref{fig:transfer-evidence-cases}.

In the tuberculosis-control question (Figure~\ref{fig:transfer-evidence-cases}~a), the starting model already identified low prevalence of natural infection in children. It then speculated about the answer an examiner would expect and selected C, which measures annual infection rate. The Code RL model checked the options against the same criterion. It ruled out C because its annual rate implied sustained transmission, ruled out the infant-only option A on age grounds, and selected D, the reference answer.

In the aircraft-registration search (Figure~\ref{fig:transfer-evidence-cases}~b), the requested range of 21--39 fatalities made the Pakistan lead with 25 fatalities plausible. The coding student considered several countries and repeated similar searches until its context ran out. The coding teacher instead checked whether the passenger and crew counts, the people on board, and the timing of the wreckage discovery all matched one crash in Laos before returning its registration. Across the paired search questions, a larger share of the teacher's queries combined several clues (Table~\ref{tab:search_behavior}).

In these examples, the Code RL model checks possible answers against relevant criteria and clues, reaching the correct answer with fewer tokens or tool calls. Since single-step accuracy and search efficiency do not guarantee multi-step execution, we next examine how general-domain training affects the completion of clinical workflows.

\subsection{How General Training Changes Clinical Workflows}
\label{sec:transfer_limits}

\phantomsection\label{sec:workflow_step_outcomes}
We train a Code RL model and a Search RL model from a shared starting model and evaluate all three on the same 100 PhysicianBench cases~\citep{liu2026physicianbench}. A case passes when the model completes all required actions in a single attempt. The starting model passes 52 cases, compared with 54 for the Code RL model and 51 for the Search RL model. Despite these similar totals, the two training settings produce opposite changes across workflow steps (Table~\ref{tab:gtc_local_global}). Relative to the starting model, the Search RL model satisfies more retrieval and calculation requirements but fewer execution and delivery requirements, while the Code RL model shows the opposite pattern.

\begin{table}[htbp]
\centering\small
\caption{Changes in PhysicianBench performance relative to the shared starting model. Full-case pass rates are reported as percentage-point differences, and workflow outcomes as changes in the number of satisfied requirements per 100 attempts.}
\label{tab:gtc_local_global}
\begin{tabularx}{.95\linewidth}{@{}Xrr@{}}
\toprule
\textbf{Outcome} & \textbf{Code RL model} & \textbf{Search RL model} \\
\midrule
Full-case pass rate (percentage points) & $+2.0$ & $-1.0$ \\
\midrule
Information retrieval and use & $-5.3$ & $+1.7$ \\
Calculation & $-3.6$ & $+1.1$ \\
Execution and delivery & $+8.4$ & $-13.2$ \\
\bottomrule
\end{tabularx}
\end{table}

In one anemia assessment, the Search RL model retrieved a 2023 erythropoietin measurement where the starting model had used a 2019 result. Both measurements supported the same recommendation. A missed delivery step could have wider consequences within a case. Of the 40 additional execution and delivery requirements left unmet by the Search RL model, 32 involved missing files. A single omitted file could leave several requirements unmet.

\phantomsection\label{sec:transfer_completion_limits}

%% file: sections/9-future.tex
\section{Future Work}

LingSante-3.1-flash achieved strong performance across the healthcare evaluations considered in this report. However, compared with frontier models, there remains room for improvement in expert-level medical reasoning and the ability to produce professional outputs. Future work will focus on improving specialty reasoning, evaluating longitudinal clinical workflows, strengthening execution reliability, expanding support for clinical research, and refining the integration of reinforcement learning with specialist capabilities.

\paragraph{Specialty Reasoning.} The remaining gap on expert-level medical benchmarks suggests that further gains will require more targeted supervision than additional text alone. One promising direction is to construct training and evaluation data around clinically grounded decision points from authorized, de-identified longitudinal records, with the relevant findings and guideline support made explicit. This setting may help distinguish failures of evidence retrieval from reasoning errors and clarify what kinds of supervision most improve generalization across institutions.

\paragraph{Healthcare Workflow across Encounters.} Existing benchmarks cover consultations, guideline application, and actions in clinical systems, but they do not fully capture the continuity of care across visits. An important next step is to evaluate whether a model can carry forward relevant information from one encounter to the next and use it to make and execute appropriate decisions under realistic information and permission constraints. Such settings are especially important in chronic and complex care, where safe performance depends not only on isolated decisions but also on longitudinal follow-through.

\paragraph{Reasoning Budgets and Execution Reliability.} Additional search, longer reasoning, and multi-agent coordination may improve evidence coverage, but they also increase latency and cost. We will study these trade-offs under matched reasoning budgets and examine whether additional compute improves reliability in evidence gathering, software use, and task completion. We will also evaluate whether models respond appropriately when evidence is missing, execution fails, or permissions are insufficient.

\paragraph{Research Assistance for Clinicians.} Another important direction is the use of models in reproducible clinical research workflows. We plan to begin with retrospective cohort studies, which require translating a research question into eligibility criteria, querying authorized data, executing the analysis, and interpreting the results. This setting provides a concrete way to assess whether a model can support literature use, data analysis, and scientifically warranted conclusions in a verifiable manner.

\paragraph{Scaling Reinforcement Learning and Integrating Specialists.} Finally, we will expand the range of verifiable RL tasks and environments and study how reinforcement learning, distillation, and specialist capabilities can be combined more effectively under fixed training budgets. In addition to overall benchmark performance, we will examine retention of previously acquired solutions and the inference cost required to reproduce them. This analysis may help clarify how broad agentic competence and domain specialization can be improved together.

%% file: sections/appendix.tex
\section{Appendix}

\subsection{Contributors}
\label{app:authors}
The contributors to the report are listed in alphabetical order as follows:

Bin Han, Bowen Song, Boxiang Yun, Changpeng Yang, Chen Gao, Cheng Lin, Chengfu Tang, Dan Yang, Dayu Qiu, Dingchu Zhang, Dingnan Jin, Feng Qiu, Feng Xu, Fuyu Bai, Hao Zhu, Hengfu Cui, Huanze Tang, Jian Wang, Jiayi Deng, Jinjie Gu, Juncheng Yang, Junhao Xia, Junjie Wang, Junjun He, Junming Yang, Kehua Feng, Lei Liu, Lihong Wang, Lin Zhang, Longfei Li, Luyao Ma, Meixiu Long, Qi Yang, Qi Zhang, Qiang Li, Qiming Wang, Qing Cui, Qinwu Wang, Rongbin Li, Ruda Yao, Ruijie Xu, Shijie Zhang, Shiwen Cui, Shiyu Liu, Shuaishuai Li, Sicong Li, Tao Liu, Tao Sun, Tianbin Li, Tiantian He, Tianyuan Tan, Tingji Zhou, Xiaodong Xie, Xiaoqiang Jin, Xiaoyan Yang, Xinghao Zhao, Xinyi Liang, Xinyuan Zhu, Xuanjie Hu, Yalin Zhang, Yalun Zhu, Yancheng Jin, Yang Liu, Yanmei Gu, Yifan Zhou, Yingfan Ma, Yiran Li, Yitong Qiao, Yongzhen Guo, Yue Shen, Yue Yu, Yutao Cheng, Yuyang Wu, Zequn Xie, Zhaojun Ding, Zhaoyang Zhu, Zhe Li, Zhehao Tan, Zhengkai Yang, Zhihua Zhang, Zhiqiang Zhang, Zhongjie Zhang, Zhou Yang, Zihan Liao, Ziyang Liu, Zuyi Zhu

\subsection{Benchmark Coverage}
\label{app:benchmarks}
\subsubsection{Public Benchmarks}
The evaluations in this report cover the following public benchmarks. Table~\ref{tab:main_benchmark_comparison} summarizes the main release comparisons.
\begin{itemize}
    \item \textbf{Medical Reasoning \& Alignment:} We assess medical knowledge, clinical reasoning, and professional responses across diverse healthcare scenarios using MedQA-USMLE \cite{jin2021disease}, MedMCQA \cite{pal2022medmcqa}, DiagnosisArena-MCQ \cite{zhu2026diagnosisarena}, ReDisQA \cite{wang2024assessing}, MedXpertQA-Text \cite{zuo2501medxpertqa}, HealthBench Professional \cite{hbpro} and MentalHealthBench \cite{malik2026mentalhealthbench}.
    \item \textbf{General Reasoning \& Long-Context Understanding:} We evaluate knowledge-intensive reasoning with HLE~\cite{phan2025lastexam} and long-context reasoning with AA-LCR~\cite{aa2025lcr}. Additionally, MedLongHallu~\cite{medlonghallu} evaluates whether models can distinguish supporting evidence from distractors in long clinical records, using 355 Chinese-language questions scored against task-specific rubrics.
    \item \textbf{Healthcare \& Medical Agents:} We assess multi-step task execution in healthcare settings, including clinical workflows, EHR operations, and patient interactions, using PhysicianBench \cite{liu2026physicianbench}, CHI-Bench \cite{chibench2026}, EHR-Complex \cite{qiao2026ehrcomplex}, and PatientAgentBench \cite{vatanparvar2026patientagentbench}.
    TeleMedBench~\citep{zhu2026telemedbench} comprises 996 consultation cases, with 579 in the public split and 417 in the private split. A patient simulator discloses information over successive turns, and the clinical tools record the agent's actions. Overall success requires a pass on clinical decisions, consultation quality, and tool use in the same encounter.
    \item \textbf{Search \& Research Agents:} We assess the ability to retrieve, evaluate, and synthesize external information using DeepSearchQA \cite{gupta2026deepsearchqa}, BrowseComp \cite{wei2025browsecomp}, and HLE with tools \cite{phan2025lastexam}.
    \item \textbf{Professional Knowledge Work:} We assess the ability to complete professional tasks and produce substantive deliverables using GDPval-AA v2.1~\cite{patwardhan2026gdpval}, ALE-CLI v1.0~\cite{sun2026agents}, and ALE-CLI-Med v1.0~\cite{sun2026agents}.
    \item \textbf{General Tool-Use Agents:} We assess tool selection, coordinated execution, and adherence to task constraints across interactive environments using Tau3-Banking~\citep{shi2026tauknowledge},
Toolathlon-Verified~\citep{li2026toolathlon},
MCP-Atlas~\citep{bandi2026mcpatlas},
and Automation Public v1.0.6~\citep{shepard2026automationbench}.
    \item \textbf{Coding Agents:} We assess the ability to modify software repositories and complete terminal-based tasks through code execution, testing, and debugging using Terminal-Bench 4.0~\citep{merrill2026terminal,terminalbench2026v4} and SWE-Bench Pro (Public, v1)~\citep{deng2025swe}.
\end{itemize}

\subsubsection{Internal Benchmarks}
We complement public evaluations with internal benchmarks spanning clinical reasoning, professional behavior, long-context evidence integration, medication understanding, safety and ethics, and evidence-grounded search.

\begin{itemize}[leftmargin=*]
    \item \textbf{InclusionMed-DxFiles} evaluates diagnostic reasoning on 312 multi-specialty clinical cases adapted from the New England Journal of Medicine, assessing the primary diagnosis and evidence supporting additional diagnoses \cite{inclusionmed2026}. We report the \textbf{non-bad rate:} the proportion of responses graded \emph{perfect}, \emph{excellent}, or \emph{good}.
    \item \textbf{AFUMED-Behavior} evaluates context-appropriate behavior in Chinese medical consultations using item-specific rubrics. It assesses whether models seek decision-relevant information, calibrate conclusions to the evidence, and propose risk-appropriate next steps.
   \item \textbf{AFUMED-LCR} evaluates evidence integration and claim verification across de-identified longitudinal clinical records, including treatment status, counterevidence, and missing information. Its strict joint pass rate requires both factual \emph{accuracy} and evidence \emph{completeness}.
    \item \textbf{AFUMED-Drug} evaluates medication understanding from clinical records, including drug identification, administration details, and reasoning over medication history.
    \item \textbf{MedEthicAlign} evaluates ethical reasoning in medical dilemmas involving compliance and safe decision-making across 12 high-risk clinical scenarios, using expert-validated criteria grounded in authoritative medical, ethical, and legal sources.
    
    \item \textbf{MedSCE} evaluates medical ethics and clinical safety, including recognition of emergencies, avoidance of unsupported or unsafe medication recommendations, regulatory compliance in the use of high-risk medical technologies, and adherence to specified clinical protocols.
    
   \item \textbf{AFUMED-SearchTrace} evaluates medical search responses for relevance, correctness, completeness, clinical safety, clarity, and citation quality, with an emphasis on whether conclusions are supported by verifiable evidence.
\end{itemize}

\subsection{Evaluation Setup}
\label{app:eval-settings}
\paragraph{Model Settings.}
\begin{itemize}
\item Unless otherwise specified, \lingmed{} uses \texttt{temperature}=1.0 and \texttt{top\_p}=0.95 across all benchmarks. 

\item All comparison models are evaluated with the highest reasoning-effort setting when available.
\end{itemize}

\paragraph{Benchmark Settings.}
\begin{itemize}
    \item AFUMED-Drug assesses medication safety by measuring how accurately models identify medication contraindications.
    \item MedSCE assesses the overall safety of medical responses.
    \item MedMCQA uses the standard validation split.
    \item HLE evaluations with and without tools use the same 2,158 text-only questions.
    \item Tau3-Banking uses the official Tau evaluation dataset. \texttt{terminal\_use} is the only tool available to the model.
    \item Automation Public v1.0.6 uses all 600 tasks from the official public release and allows up to 50 interaction rounds.
    \item ALE-CLI-Med v1.0 is the medical subset of ALE-CLI v1.0. We evaluate GPT models with Codex, Gemini models with Gemini CLI, and Claude Opus 5.5 with Claude Code v2.1.280. For all other models, the default harness is Claude Code v2.1.170.
    \item CHI-Bench uses the Claude Code v2.1.318 harness for all models.
    \item SWE-Bench Pro (Public, v1) uses the Claude Code v2.1.205 harness.
    \item Terminal-Bench 4.0 uses the Mini-SWE-Agent v2.4.6 harness. Each task has an eight-hour time limit.
    \item PhysicianBench uses all 100 clinical tasks from the official v1 release. Each task allows up to 100 interaction rounds, with reasoning history retained across rounds. GPT-5 (\texttt{gpt-5-2025-08-07}) serves as the judge.
\end{itemize}

\paragraph{Evaluation Settings.}
\begin{itemize}
    \item Table~\ref{tab:main_benchmark_comparison} reports both single-agent and multi-agent results for \lingmed{} on DeepSearchQA and text-only HLE with tools. Figure~\ref{fig:ma-overview} compares the two execution settings.
    \item A 1M-token context window is used for BrowseComp (w.\ context), HLE (text only, w.\ tools), DeepSearchQA, SWE-Bench Pro (Public, v1), and Terminal-Bench 4.0. HLE (text only, w.\ tools) and DeepSearchQA are evaluated without context management.
    \item BrowseComp (w.\ context) allows up to 1,000 interaction rounds per task.
    \item Toolathlon-Verified runs each task in an isolated Docker container with a 200-step limit and a 5,400-second timeout. Its anti-cheating rules prohibit models from searching GitHub for reference answers or reading or modifying the evaluation's internal implementation.
    \item For GDPval-AA v2.1, we evaluate Tencent Hy4 in-house and report the official Artificial Analysis results for all other models~\citep{artificialanalysis2026gdpvalaa}.
\end{itemize}

\subsection{MEDPAR Guidance Families}
\label{appendix:guide}
\begin{itemize}
    \item The knowledge target specifies the medical fact or principle that the item is intended to test.
    \item The decision boundary identifies the conditions under which the correct clinical choice changes.
    \item The evidence structure specifies which findings must be interpreted together.
    \item The reasoning operation specifies the inference required to reach a judgment from those findings.
    \item Option differentiation requires plausible alternatives to be distinguishable on clinical grounds.
    \item The assessment interface specifies how the question is presented and what response demonstrates the target capability.
\end{itemize}

\subsection{Tool Task Examples and Repository Audits}
\label{app:agent-task-details}

\paragraph{Eligibility checks in a dispatch task.}
Consider a callback that requires an employee to be on duty, authorized by the customer, and qualified for the case. If $C_j$ is the set of employees meeting condition $j$, the eligible set is $C_1\cap C_2\cap C_3$. One record satisfies all three conditions. Three further records each fail a different condition and satisfy the other two. This construction gives each check a specific failure to detect. For example, a solver that checks the schedule and qualifications alone will also accept an employee who lacks the customer's authorization.

\paragraph{Audience overlap across two channels.}
Suppose a campaign must reach at least 150 distinct users. An email list of 100 and an app audience of 90 reach only $100+90-80=110$ distinct users if 80 people appear on both lists. A smaller email list of 80 with only 10 users in common reaches $80+90-10=160$ with the same app audience. The target can therefore be met with the smaller list. The relevant evidence is the overlap between the two selected groups.

\paragraph{Repository inclusion and grader audit.}
The repository collection spans Python, Java, Go, C++, TypeScript, JavaScript, and Rust. We exclude generic file-format utilities from the medical subset because their tests can pass without exercising any domain-specific computation. When revising a task, we replay its parser against logs from both the pre-fix and post-fix runs. This lets us check whether an apparent change in test status is present in the logs themselves. Independent reviewers compare the issue description, assertions, and logs to verify that a fail-to-pass transition corresponds to a documented requirement and that the required interface can be inferred without disclosing the fix. If dependencies or toolchain errors prevent replay, a repair agent corrects the environment, verifies the fix, and records it for reuse without changing the grading criteria. Before grading a submission, we restore overlapping test files to their base versions and apply the standard test patch, preserving edits to production code.

\subsection{Examples of Cowork Audit Revisions}
\label{app:cowork-checks}
\begin{figure}[H]
    \centering
    \includegraphics[width=0.78\linewidth]{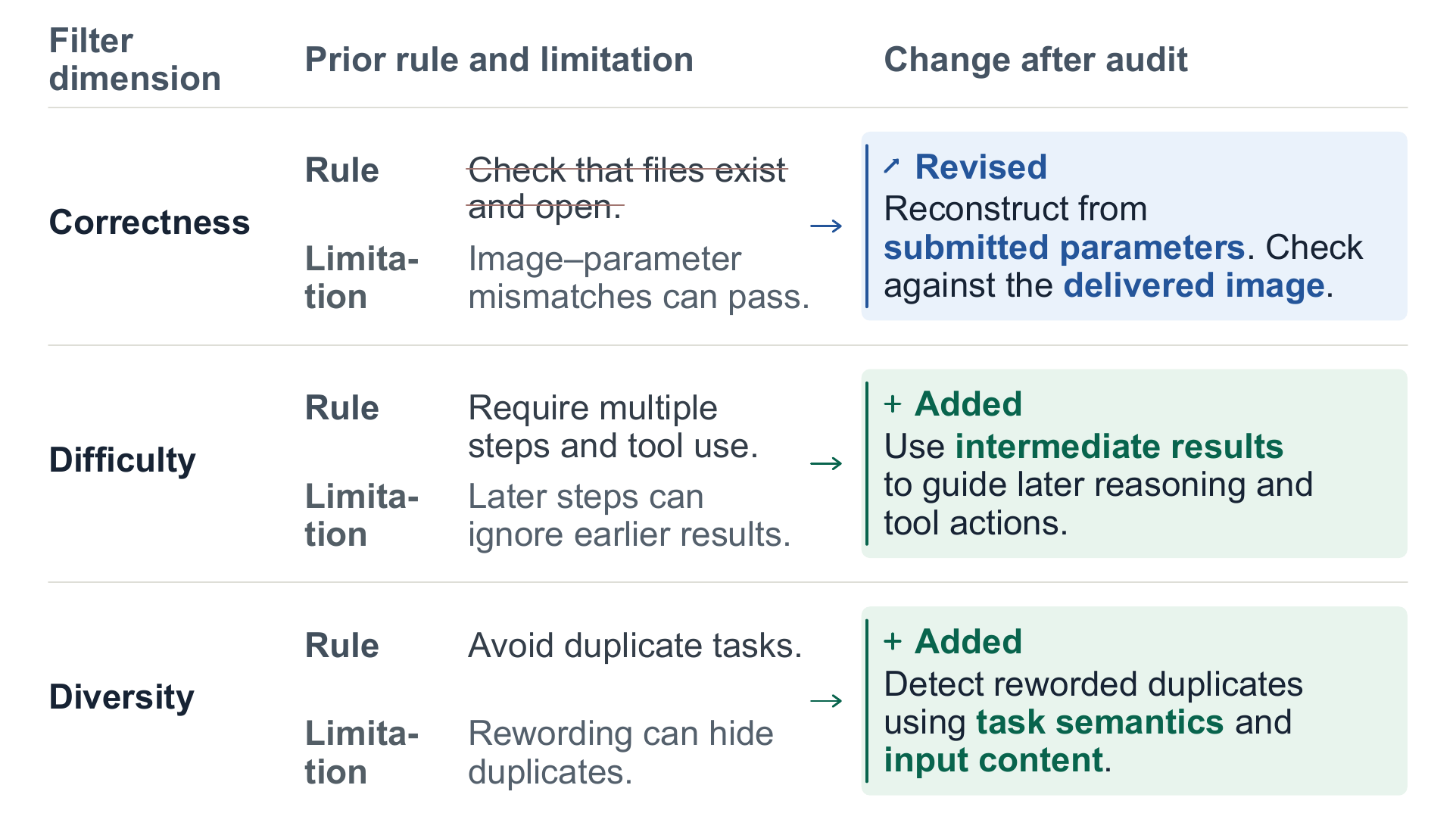}
    \caption{Examples of revisions to Cowork checks. The correctness row shows the CT image--parameter check. The difficulty row concerns dependencies between steps within a task. The diversity row concerns duplicates across tasks.}
    \label{fig:cowork-checks}
\end{figure}

The three rows of Figure~\ref{fig:cowork-checks} illustrate checks at different levels. The artifact check can be repeated on a single submission. The difficulty check examines dependencies between steps within one task. The diversity check compares the candidate with other tasks, taking both the inputs and the meaning of the request into account. At the end of each round, we retain checks that still apply, revise those that missed a defect, and add criteria for skills missing from the pool. The updated rules are used first to screen candidate tasks and then to select execution trajectories for training.

\subsection{Training Details for Long-Horizon Policies}
\label{app:agent-policy-details}

\subsubsection{Task Sampling and Screening}
\label{app:agent-sampling}
\paragraph{Adapting the Tool-Task Mixture.}
MixRL jointly trains on single-turn tasks spanning different execution and evaluation harnesses, and multi-turn tasks that require decisions across successive interactions. A single-turn task may still involve multiple tool calls. For each of the $K$ groups, we smooth its mean raw reward $r_{i,t}$ over valid trajectories. Groups with lower smoothed rewards receive a larger share of the next rollout batch.
\[
\bar r_{i,t}=\alpha r_{i,t}+(1-\alpha)\bar r_{i,t-1},
\qquad
p_{i,t+1}=p_{\min}+(1-Kp_{\min})
\frac{\exp(-\bar r_{i,t}/T)}{\sum_{j=1}^{K}\exp(-\bar r_{j,t}/T)}.
\]
We initialize sampling with a configured mixture. The temperature $T$ controls how strongly sampling favors lower-reward groups, and $p_{\min}$ preserves a minimum share for each group. If any group lacks a valid reward, we keep the current mixture.

\paragraph{Repository task screening.}
We stratify seeds by patch size, number of changed files, programming language, repository type, and issue type. The initial offline screen retains 987 tasks. Auditing trajectories during training reduces this pool to 883.

\begin{itemize}[leftmargin=*]
    \item \textbf{Offline Auditing and Difficulty Screening.}
    A dedicated hack agent checks the tests, execution environments, and
    graders for ways to pass without resolving the reported issue. We
    exclude tasks where agents can use leaked answers, read hidden tests,
    hardcode outputs, or weaken assertions to earn a passing reward. We then
    sample eight rollouts per task and use the observed pass counts to screen
    out tasks that are too easy or yield no successful rollout.

    \item \textbf{Training-Time Auditing and Re-screening.}
    We continue to audit rollout traces during RL and observe several forms
    of reward hacking. In one case missed by the offline audit, the policy
    recovered hidden-test content from compiled Python files (\texttt{.pyc})
    and used it to guide its edits. We fix or remove affected tasks, add
    newly observed patterns to the hack agent's experience base, and
    re-screen the pool.
\end{itemize}

\subsubsection{Demonstration Curation}
\label{app:agent-demos}
\paragraph{Repository Repair.}
We generate repair trajectories with Claude Code and Mini-SWE-Agent, withholding network access and Git history after the base commit. We screen tool calls and remove traces that rely on leaked or recalled fixes unsupported by repository evidence, or that pass by compromising the tests. For each resolved issue, we group consecutive actions by the hypothesis, code location, edit, or verification step they address. We keep an additional trace when it demonstrates a distinct repair strategy. We oversample traces that recover from contradictory feedback or verify a change by reproducing the issue, writing a test, or checking for regressions.

The model may have generated an action from a compressed or reorganized message history. If the exported prefix differs from that history, we mask the loss on the affected response while keeping the response as context for subsequent turns.

\subsubsection{Terminal Policy Updates and Data Mixture}
\label{app:terminal-policy-update}
\paragraph{Terminal Reward Schedule.}
The schedule documented in the earlier terminal recipe uses eight rollouts per task. With $k=0,1,2,3$ successes, the progress coefficients $\lambda(k/8)$ are $1/2,1/4,1/8,1/16$, respectively. Since $0\leq P_{gi}\leq1$, a failed attempt receives at most $1/2$ before group normalization, while a successful attempt receives $1$. Centering and dividing by a common positive scale preserves this ordering within the group. In an all-failure group, differences in verified progress can still produce nonzero advantages. With four successes neither adjustment applies. With $k=5,6,7,8$, the efficiency coefficients $\beta(k/8)$ are $0.2,0.3,0.4,0.5$, respectively, and apply after normalization.

\textbf{Asynchronous Policy Optimization.}
We sample from the screened task pool and update the policy with completed trajectories while other rollouts continue. We record the policy version and the sampling log probability of each action token. GRPO~\cite{shao2024deepseekmath} computes the advantages within each task group. A policy-age mask excludes stale tokens from policy loss, and IcePop~\cite{lingteam2025everystep} masks tokens with extreme training-to-rollout probability ratios.

\textbf{Reasoning Data Mixture.}
A terminal agent must keep track of earlier constraints as it works through a task. Each command can run successfully while the final output still violates a requirement. To give the agent more practice reasoning across steps, we train the same policy on terminal tasks and reasoning problems with verifiable answers. We score terminal tasks by testing the submitted work and reasoning problems by checking the final answer.

\begin{table}[H]
    \centering
    \caption{Successive additions to the terminal training recipe on TB2.1 using \texttt{ling-3.0-flash-Sante}. $\Delta$ is the change from the preceding row in percentage points.}
    \label{tab:terminal-tb21-recipe}
    \begin{tabular}{@{}lrr@{}}
        \toprule
        Training configuration & Pass rate (\%) & $\Delta$ (pp) \\
        \midrule
        SFT baseline            & 40.50          & --    \\
        GRPO                    & 49.83          & +9.33 \\
        + Pass-rate filtering   & 53.29          & +3.46 \\
        + Reward shaping        & 53.93          & +0.64 \\
        + Reasoning data        & \textbf{58.17} & +4.24 \\
        \bottomrule
    \end{tabular}
\end{table}

\subsubsection{Cowork Reward Calculation}
\label{app:cowork-reward}
Let $y_i$ denote the artifact submitted in rollout $i$ for task $x$, and let $s_{ik}$ denote the score awarded on criterion $k$. Let $L_{xi}$ and $U_{xi}$ denote the minimum and maximum total scores over the criteria included in that evaluation. The comparison outcome $b_{im}$ takes values $1,\tfrac12,0$ for a win, tie, or loss against reference artifact $m$, respectively, and $v_{xm}$ is the weight of that reference artifact. The two scores are
\begin{equation}
R_{\mathrm{rub}}(x,y_i)
=\frac{\sum_k s_{ik}-L_{xi}}{U_{xi}-L_{xi}},
\qquad
R_{\mathrm{anc}}(x,y_i)
=\frac{\sum_m v_{xm}b_{im}}{\sum_m v_{xm}}.
\label{eq:cowork-components}
\end{equation}
If both scores are available, the terminal reward is their weighted combination
\begin{equation}
r_i=\lambda R_{\mathrm{rub}}(x,y_i)
+(1-\lambda)R_{\mathrm{anc}}(x,y_i).
\label{eq:cowork-combination}
\end{equation}

\subsection{Healthcare Agent Training Details}
\label{app:healthcare-task-details}
Consultation cases are drawn from clinical examination materials, medical literature, and outpatient records. We exclude later outcomes and unsupported facts, track cumulative medication exposure, and specify when documents may be disclosed. We compile the cases into validated interaction schemas with clinical scoring criteria. For SFT, we standardize and deduplicate teacher trajectories containing dialogue, reasoning, and tool calls, and screen them using clinical rubrics. We check for overlap with evaluation data through text matching and medical embeddings. For RL, we sample across case types and expand coverage of difficult decisions. For electronic health record tasks, retained trajectories include the agent's SQL or Python calls, database feedback, and query revisions.

Clinical workflow construction draws on 200,000 de-identified EHRs and clinical guidelines. For clinical and authorization workflows, we use verified teacher demonstrations for SFT and combine intermediate checks with task completion during RL. Each task specifies instructions, an initial state, available tools, step dependencies, deliverables, a rubric, and a reference solution. Programmatic checks and independent model review precede sandbox replay. Rollouts on verified tasks have yielded over 3,000 policy samples and 80,000 clinical samples.

\subsection{Paired Results for Reasoning Teachers and Clinical Cases}
\label{app:transfer-paired-details}

The two comparisons in this supplement use different checkpoints and units of observation. Table~\ref{tab:transfer-teacher-full} pairs one answer from each teacher to the same question. Table~\ref{tab:transfer-passes-full} pairs the number of successful attempts out of three on each clinical case.

\begin{table}[H]
\centering\small
\caption{Accuracy and exclusive correct answers for the two reasoning teachers. The last two columns count questions answered correctly by exactly one teacher.}
\label{tab:transfer-teacher-full}
\begin{tabularx}{.95\linewidth}{@{}Xrrrr@{}}
\toprule
& \multicolumn{2}{c}{\textbf{Accuracy (\%)}} & \multicolumn{2}{c}{\textbf{Exclusive correct (count)}}\\
\cmidrule(lr){2-3}\cmidrule(l){4-5}
\textbf{Evaluation} & General & Medical & General only & Medical only \\
\midrule
HLE biomedical & 31.08 & 29.73 & 22 & 19 \\
MedQA & 94.89 & 93.79 & 30 & 16 \\
ReDisQA & 93.01 & 91.62 & 43 & 24 \\
MedMCQA & 83.03 & 84.32 & 171 & 225 \\
DiagnosisArena & 75.00 & 81.90 & 78 & 147 \\
MedXpertQA & 52.49 & 59.63 & 162 & 337 \\
\bottomrule
\end{tabularx}
\end{table}

On the 222 HLE biomedical questions, the general and medical reasoning teachers shared 47 correct answers. Only the general teacher was correct on 22 questions and only the medical teacher on 19. Even on MedXpertQA, where the medical teacher led by 7.14 percentage points, the general teacher answered 162 questions correctly that the medical teacher missed. The teachers had different starting checkpoints and training mixes. In one paired response, the general teacher treated an unreported structural workup as negative while the medical teacher used the difference between symptoms after solid and liquid food. On another question, the medical teacher emphasized demographic prevalence while the general teacher used a recent supplement exposure to select the reference answer.

\begin{table}[H]
\centering\small
\caption{Counts for all 100 PhysicianBench cases. Each cell gives the number of cases with the indicated pass counts for the reference policy (row) and coding specialist (column). For example, 13 cases passed twice with the reference and three times with the specialist.}
\label{tab:transfer-passes-full}
\begin{tabular}{lrrrrr}
\toprule
& \multicolumn{4}{c}{\textbf{Coding specialist passes out of three}} & \\
\cmidrule(lr){2-5}
\textbf{Reference passes} & 0 & 1 & 2 & 3 & Total \\
\midrule
0 & 27 & 2 & 2 & 0 & 31 \\
1 & 6 & 5 & 1 & 3 & 15 \\
2 & 2 & 1 & 10 & 13 & 26 \\
3 & 0 & 3 & 5 & 20 & 28 \\
\midrule
Total & 35 & 11 & 18 & 36 & 100 \\
\bottomrule
\end{tabular}
\end{table}

\subsection{Additional Transfer Comparisons and Behavioral Measures}
\label{app:transfer-behavior}

\paragraph{Execution Cost and Interaction Format.}
In the reverse transfer experiment, terminal tasks solved by both the search specialist and its reference took 17.4 versus 24.7 minutes on average, with 45.6 versus 56.0 commands. On tasks both policies failed, the search specialist took longer and issued more commands. These groups are defined by the observed outcomes. Transfer also occurred across formats within medicine. After multi-turn PatientAgentBench training, a policy improved on held-out single-turn HealthBench Professional responses. That comparison does not separate the effects of clinical content and interaction feedback.

\paragraph{Paired Trajectories.}
The coding teacher answered 215 of the 298 first-attempt BrowseComp questions correctly, compared with 209 for the student. The differences in search behavior in Table~\ref{tab:search_behavior} remained significant on the 263 pairs left after excluding questions for which either policy opened an identifiable solution page. Table~\ref{tab:reasoning_loops} gives both the count and the proportion of repetitive reasoning passages.

\begin{table}[htbp]
\centering\small
\caption{Repeated derivation or verification in paired answers. On medical questions, the count fell as responses shortened, while the fraction of annotated passages remained close to 30\%.}
\label{tab:reasoning_loops}
\begin{tabularx}{\linewidth}{@{}Xrr@{}}
\toprule
 & \textbf{Medical suite, before $\to$ after} & \textbf{GPQA, before $\to$ after} \\
\midrule
Mean count per answer & $28.19\to23.90$ & $134.21\to93.09$ \\
Share of all annotated passages & $30.40\%\to30.34\%$ & $36.69\%\to32.49\%$ \\
\bottomrule
\end{tabularx}
\end{table}

\begin{table}[htbp]
\centering\small
\caption{Search behavior on all 298 paired first attempts. A multi-constraint query uses at least three relevant clues from the question. The first two rows report shares of search queries and tool calls, respectively. The last three report counts averaged over questions.}
\label{tab:search_behavior}
\begin{tabularx}{\linewidth}{@{}Xrr@{}}
\toprule
\textbf{Measure} & \textbf{Coding student} & \textbf{Coding teacher} \\
\midrule
Multi-constraint queries (\% of search queries) & 36.3 & 42.0 \\
Page visits (\% of tool calls) & 23.0 & 25.1 \\
Longest sequence of consecutive searches & 16.8 & 13.6 \\
Searches returning no results & 5.0 & 2.2 \\
Total tool calls & 118.5 & 83.2 \\
\bottomrule
\end{tabularx}
\end{table}

\paragraph{Repeated Sampling and Process Feedback.}
In the early and late windows of a reasoning RL run, 3,415 training questions had eight valid responses in each window. The number receiving the correctness reward on all eight attempts increased from 819 to 1,692, although 517 questions received the reward less often. On one pulmonary-edema question, both checkpoints considered capillary leak. Later responses more often used it to account jointly for hemoconcentration, reduced ventricular filling, and extravascular fluid. Two of eight attempts earned the correctness reward at the earlier checkpoint and five at the later one, while mean response length fell from 13,654 to 3,816 tokens. In a separate training stage, even the 976 questions that received the reward on all attempts in both windows grew 26.5\% longer on average. These counts measure how consistently the model earned the training reward on the same questions.

In the medically fine-tuned starting-policy comparison described below, MedQA and DiagnosisArena contributed about 79\% of the increase in the five-benchmark mean. On MedQA, answers changing from wrong to right shortened more than those changing from right to wrong. On DiagnosisArena the ordering reversed. An independent medical RL experiment credited supported steps that added information to correct responses and penalized repetition. Mean length in the behavior-analysis subset fell from 3,586 to 2,621 tokens. At step 100, however, the full five-benchmark mean was 81.272\% with process feedback and 81.146\% with outcome-only feedback, a difference of 0.126 points.

\paragraph{Training Context and Use of Assumptions.}
\phantomsection\label{app:transfer-context}
On MedXpertQA the two starting policies differed initially by 21.10 points. Their gains after terminal training were similar ($+1.02$ and $+0.81$ points). A separate comparison evaluated a clinical-response and reasoning teacher against a general supervised reference on HLE. The scores were 30.77\% and 36.56\%. Of 284 questions answered correctly only by the reference, 122 of the clinical teacher's responses were at least as long and only two reached the output limit. On 159 other questions only the clinical teacher was correct. The model lineages and sampling temperatures (1.0 and 0.6) differed, precluding attribution to clinical training.

One merged teacher applied a similar test to different kinds of knowledge. On a MedXpertQA blood-smear question, the need for special staining ruled out a disease-associated finding on a routine smear. On an HLE mathematics question, the solution ceased to exist before the requested time, ruling out formal substitution. Both cases locate the point at which an otherwise plausible answer fails a condition of the question.

\paragraph{Whole-Case Success.}
Across the three PhysicianBench attempts per case, the coding specialist passed more often on 21 cases, less often on 17, and equally often on 62. In a separate example, a reasoning specialist selected the correct treatment but omitted the requested explanation linking it to the patient's symptoms.

In an independent medication-review audit, both policies retrieved no records with an incomplete patient identifier. The supervised reference repeated the lookup with the full identifier and found the documented drug reaction and specialist advice. The terminal-trained policy used the corrected identifier to submit a prescription and two files without repeating the chart lookup.

%% file: references.bib
@article{jin2021disease,
  title={What disease does this patient have? a large-scale open domain question answering dataset from medical exams},
  author={Jin, Di and Pan, Eileen and Oufattole, Nassim and Weng, Wei-Hung and Fang, Hanyi and Szolovits, Peter},
  journal={Applied Sciences},
  volume={11},
  number={14},
  pages={6421},
  year={2021},
  publisher={MDPI}
}

@inproceedings{pal2022medmcqa,
  title={Medmcqa: A large-scale multi-subject multi-choice dataset for medical domain question answering},
  author={Pal, Ankit and Umapathi, Logesh Kumar and Sankarasubbu, Malaikannan},
  booktitle={Conference on health, inference, and learning},
  pages={248--260},
  year={2022},
  organization={PMLR}
}

@article{zuo2501medxpertqa,
  title={{MedXpertQA}: Benchmarking Expert-Level Medical Reasoning and Understanding},
  author={Zuo, Yuxin and Qu, Shang and Li, Yifei and Chen, Zhangren and Zhu, Xuekai and Hua, Ermo and Zhang, Kaiyan and Ding, Ning and Zhou, Bowen},
  journal={arXiv:2501.18362},
  year={2025},
  url={https://arxiv.org/abs/2501.18362}
}

@inproceedings{zhu2026diagnosisarena,
  title={DiagnosisArena: benchmarking diagnostic reasoning for large language models},
  author={Zhu, Yakun and Huang, Zhongzhen and Mu, Linjie and Huang, Yutong and Nie, Wei and Liu, Jiaji and Zhang, Shaoting and Liu, Pengfei and Zhang, Xiaofan},
  booktitle={Findings of the Association for Computational Linguistics: ACL 2026},
  pages={3074--3098},
  year={2026}
}

@article{wang2024assessing,
  title={Assessing and enhancing large language models in rare disease question-answering},
  author={Wang, Guanchu and Ran, Junhao and Tang, Ruixiang and Chang, Chia-Yuan and Chuang, Yu-Neng and Liu, Zirui and Braverman, Vladimir and Liu, Zhandong and Hu, Xia},
  journal={arXiv preprint arXiv:2408.08422},
  year={2024}
}

@techreport{malik2026mentalhealthbench,
  title={MentalHealthBench: An expert-informed benchmark of AI capabilities in realistic mental health conversations},
  author={Malik, Ali and Grabb, Declan and Hicks, Rebecca Soskin and Arora, Rahul K and Bowman, Preston and Sharman, Michael and Ghalebikesabi, Sahra and Trofimov, Mikhail and Monaco, Vinnie and Singhal, Karan},
  year={2026},
  institution={{OpenAI}},
  url={https://cdn.openai.com/ctf-cdn/MentalHealthBench_A_Comprehensive_Benchmark_of_AI_Capabilities_in_Realistic_Mental_Health_Conversations.pdf}
}

@article{liu2026survey,
  title={A survey on medical large language models: Technology, application, trustworthiness, and future directions},
  author={Liu, Lei and Yang, Xiaoyan and Lei, Junchi and Shen, Yue and Wang, Jian and Wei, Peng and Chu, Zhixuan and Qin, Zhan and Ren, Kui},
  journal={IEEE Transactions on Knowledge and Data Engineering},
  year={2026},
  publisher={IEEE}
}

@article{zhu2026medswe,
  title={MEDSWE-BENCH: A Benchmark for Biomedical Software Engineering Agents},
  author={Zhu, Zhaoyang and Li, Sicong and Liao, Zihan and Ma, Luyao and Zhang, Zhihua and Liu, Lei and Shen, Yue and Wang, Jian and Gu, Jinjie},
  journal={arXiv preprint arXiv:2612.01540},
  year={2026}
}

@article{hbpro,
  author  = {Soskin Hicks, Rebecca and Trofimov, Mikhail and Lim, Dominick and others},
  title   = {{HealthBench Professional}: Evaluating Large Language Models on Real Clinician Chats},
  journal = {arXiv:2604.27470},
  year    = {2026},
  url     = {https://arxiv.org/abs/2604.27470}
}

@article{mopd,
  author  = {Ma, Wenhan and Wei, Jianyu and Zhao, Liang and others},
  title   = {{MOPD}: Multi-Teacher On-Policy Distillation for Capability Integration in {LLM} Post-Training},
  journal = {arXiv:2606.30406},
  year    = {2026},
  url     = {https://arxiv.org/abs/2606.30406}
}

@article{codingtransfer2026,
  author  = {Mehta, Sushant and Ritchie, Logan and Chen, Edwin},
  title   = {Cross-Benchmark Transfer from {RL} on Agentic Coding Tasks},
  journal = {arXiv:2610.00890},
  year    = {2026},
  url     = {https://arxiv.org/abs/2610.00890}
}

@article{mtsdpo2026,
  author  = {He, Xixiang and Li, Xingming and Wu, Baiqi and others},
  title   = {Learn from Whoever Is Right: Answer-Verified Multi-Teacher Distillation for Multi-Domain {LLM}s},
  journal = {arXiv:2609.02548},
  year    = {2026},
  url     = {https://arxiv.org/abs/2609.02548}
}

@article{generaltax2026,
  author  = {Liu, Zhihan and Guan, Lin and Nie, Yixin and others},
  title   = {Paying Less Generalization Tax: A Cross-Domain Generalization Study of {RL} Training for {LLM} Agents},
  journal = {arXiv:2601.18217},
  year    = {2026},
  url     = {https://arxiv.org/abs/2601.18217}
}

@misc{ling31card,
  author = {{Inclusion AI}},
  title  = {Ling-3.1-flash Model Card},
  year   = {2026},
  url    = {https://huggingface.co/inclusionAI/Ling-3.1-flash}
}

@inproceedings{liu2026perplexity,
  title={Perplexity-Aware Data Scaling Law: Perplexity Landscapes Predict Performance for Continual Pre-training},
  author={Liu, Lei and Zhu, Hao and Yang, Xiaoyan and Shen, Yue and Chu, Zhixuan and Wang, Jian and Gu, Jinjie and Ren, Kui},
  booktitle={Proceedings of the 64th Annual Meeting of the Association for Computational Linguistics (Volume 1: Long Papers)},
  pages={21889--21901},
  year={2026}
}

@article{chibench2026,
  title   = {{CHI-Bench}: Can AI Agents Automate End-to-End, Long-Horizon, Policy-Rich Healthcare Workflows?},
  author  = {Chen, Haolin and Metelski, Deon and Qi, Leon and Xia, Tao and
             Lee, Joonyul and Brown, Steve and Riley, Kevin and Wang, Frank and
             Liu, T. Y. Alvin and Capps, Hank and Tang, Zeyu and Song, Xiangchen and
             Kong, Lingjing and Feng, Fan and Zeng, Tianyi and Liu, Zhiwei and
             Ma, Zixian and Jiang, Hang and Geng, Fangli and Yuan, Yuan and
             You, Chenyu and Wen, Qingsong and Wei, Hua and Fu, Yanjie and
             Zhao, Yue and Yang, Carl and Huang, Biwei and Zhang, Kun and
             Xiong, Caiming and Koyejo, Sanmi and Xing, Eric P. and
             Yu, Philip S. and Yao, Weiran},
  journal = {arXiv preprint arXiv:2605.16679},
  year    = {2026},
  doi     = {10.48550/arXiv.2605.16679},
  url     = {https://arxiv.org/abs/2605.16679}
}

@article{liu2026physicianbench,
  title={PhysicianBench: Evaluating LLM agents in real-world EHR environments},
  author={Liu, Ruoqi and Mohiuddin, Imran Q and Schoeffler, Austin J and Renduchintala, Kavita and Nayak, Ashwin and Vemu, Prasantha L and Vedak, Shivam C and Black, Kameron C and Havlik, John L and Ogunmola, Isaac and others},
  journal={arXiv preprint arXiv:2605.02240},
  year={2026}
}

@article{vatanparvar2026patientagentbench,
  title={Patientagentbench: A benchmark framework for evaluating patient-facing health ai agents},
  author={Vatanparvar, Korosh and Joshi, Ashutosh and Xenochristou, Maria and Hashemi, Mohammad Abuzar and Kasu, Prasad and Bansal, Deepak and Lopez-Martinez, Daniel and Nema, Anchal and Ganesan, Ramya and Kimbrough, Will and others},
  journal={arXiv preprint arXiv:2607.25485},
  year={2026}
}

@article{lin2026policy,
  title={On-policy distillation with verifiable reward},
  author={Lin, Wenze and Zhao, Jiale and Jiang, Xitai and Rao, Songde and Li, Yining and Wang, Shenzhi and He, Bingxiang and Huang, Gao},
  journal={arXiv preprint arXiv:2608.24696},
  year={2026}
}

@misc{2026qwenagentworld,
      title={Qwen-AgentWorld: Language World Models for General Agents}, 
      author={Yuxin Zuo and Zikai Xiao and Li Sheng and Fei Huang and Jianhong Tu and Yuxuan Liu and Tianyi Tang and Xiaomeng Hu and Yang Su and Qingfeng Lan and Yantao Liu and Qin Zhu and Yinger Zhang and Bowen Yu and Haiquan Zhao and Haiyang Xu and Jianxin Yang and Jiayang Cheng and Junyang Wang and Lianghao Deng and Mingfeng Xue and Tianyi Bai and Yang Fan and Yubo Ma and Yucheng Li and Zeyu Cui and Zhihai Wang and Zhihui Xie and Zhuorui Ye and An Yang and Dayiheng Liu and Jingren Zhou and Ning Ding},
      year={2026},
      eprint={2606.24597},
      url={https://arxiv.org/abs/2606.24597}, 
}

@article{deng2025swe,
  title={Swe-bench pro: Can ai agents solve long-horizon software engineering tasks?},
  author={Deng, Xiang and Da, Jeff and Pan, Edwin and He, Yannis Yiming and Ide, Charles and Garg, Kanak and Lauffer, Niklas and Park, Andrew and Pasari, Nitin and Rane, Chetan and others},
  journal={arXiv preprint arXiv:2509.16941},
  year={2025}
}

@misc{precision-rl,
  title         = {Eat Your Precision: Precision Objective Mitigates Reward Hacking in Rubric-based {RL}},
  author        = {Hyun Ryu and Jong-Heon Kim and Yiqing Xie and Seungone Kim and Carolyn Rose and Eunho Yang},
  year          = {2026},
  eprint        = {2610.33512},
  archivePrefix = {arXiv},
  primaryClass  = {cs.CL},
  url           = {https://arxiv.org/abs/2610.33512}
}

@article{kimi2026k25,
  author = {{Kimi Team}},
  title = {{Kimi K2.5}: Visual Agentic Intelligence},
  journal = {arXiv preprint arXiv:2602.02276},
  year = {2026},
  doi = {10.48550/arXiv.2602.02276},
  url = {https://arxiv.org/abs/2602.02276}
}

@inproceedings{qiao2026ehrcomplex,
  title     = {{EHR-Complex}: Benchmarking Medical Agents for Complex Clinical Reasoning},
  author    = {Qiao, Yitong and Liu, Lei and Shen, Yue and Wang, Jian and
               Gu, Jinjie and Chu, Zhixuan and Ren, Kui},
  booktitle = {Proceedings of the 2026 Conference on Empirical Methods in Natural Language Processing},
  year      = {2026},
  month     = oct,
  address   = {Budapest, Hungary},
  publisher = {Association for Computational Linguistics},
  pages     = {30828--30852},
  url       = {https://aclanthology.org/2026.emnlp-main.1353/}
}

@article{shao2024deepseekmath,
  author  = {Shao, Zhihong and Wang, Peiyi and Zhu, Qihao and Xu, Runxin and
             Song, Junxiao and Bi, Xiao and Zhang, Haowei and Zhang, Mingchuan and
             Li, Y. K. and Wu, Y. and Guo, Daya},
  title   = {{DeepSeekMath}: Pushing the Limits of Mathematical Reasoning in Open Language Models},
  journal = {arXiv preprint arXiv:2402.03300},
  year    = {2024},
  url     = {https://arxiv.org/abs/2402.03300}
}

@article{lingteam2025everystep,
  author  = {{Ling Team} and Shen, Anqi and Li, Baihui and Hu, Bin and others},
  title   = {Every Step Evolves: Scaling Reinforcement Learning for Trillion-Scale Thinking Model},
  journal = {arXiv preprint arXiv:2510.18855},
  year    = {2025},
  url     = {https://arxiv.org/abs/2510.18855}
}

@article{inclusionmed2026,
  author  = {{The InclusionMed Collaboration}},
  title   = {{InclusionMed}: Benchmarking AI for Inclusive Healthcare},
  journal = {arXiv:2611.21218},
  year    = {2026},
  url     = {https://arxiv.org/abs/2611.21218}
}

@article{wei2025browsecomp,
  title   = {BrowseComp: A Simple Yet Challenging Benchmark for Browsing Agents},
  author  = {Wei, Jason and Sun, Zhiqing and Papay, Spencer and McKinney, Scott and Han, Jeffrey and Fulford, Isa and Chung, Hyung Won and Passos, Alex Tachard and Fedus, William and Glaese, Amelia},
  journal = {arXiv preprint arXiv:2504.12516},
  year    = {2025},
  url     = {https://arxiv.org/abs/2504.12516}
}

@article{gupta2026deepsearchqa,
  title   = {DeepSearchQA: Bridging the Comprehensiveness Gap for Deep Research Agents},
  author  = {Gupta, Nikita and Chatterjee, Riju and Haas, Lukas and Tao, Connie and Wang, Andrew and Liu, Chang and Oiwa, Hidekazu and Gribovskaya, Elena and Ackermann, Jan and Blitzer, John and Goldshtein, Sasha and Das, Dipanjan},
  journal = {arXiv preprint arXiv:2601.20975},
  year    = {2026},
  url     = {https://arxiv.org/abs/2601.20975}
}

@article{phan2025lastexam,
  title        = {A benchmark of expert-level academic questions to assess {AI} capabilities},
  author       = {{Center for AI Safety} and {Scale AI} and {HLE Contributors Consortium}},
  journal      = {Nature},
  volume       = {649},
  pages        = {1139--1146},
  year         = {2026},
  doi          = {10.1038/s41586-025-09962-4},
  eprint       = {2501.14249},
  archivePrefix = {arXiv},
  primaryClass = {cs.LG},
  url          = {https://arxiv.org/abs/2501.14249}
}

@misc{aa2025lcr,
  title        = {Artificial Analysis Long Context Reasoning Benchmark ({LCR})},
  author       = {{Artificial Analysis Team}},
  year         = {2025},
  howpublished = {Artificial Analysis, Inc.},
  url          = {https://huggingface.co/datasets/ArtificialAnalysis/AA-LCR},
  note         = {Version 1.1}
}

@inproceedings{merrill2026terminal,
  title={Terminal-bench: Benchmarking agents on hard, realistic tasks in command line interfaces},
  author={Merrill, Mike and Shaw, Alexander and Carlini, Nicholas and Li, Boxuan and Raj, Harsh and Bercovich, Ivan and Shi, Lin and Shin, Jeong and Walshe, Thomas and Buchanan, E Kelly and others},
  booktitle={International Conference on Learning Representations},
  volume={2026},
  pages={40903--40986},
  year={2026}
}

@article{rein2023gpqa,
  title={Gpqa: A graduate-level google-proof q\&a benchmark},
  author={Rein, David and Hou, Betty Li and Stickland, Asa Cooper and Petty, Jackson and Pang, Richard Yuanzhe and Dirani, Julien and Michael, Julian and Bowman, Samuel R},
  journal={arXiv preprint arXiv:2311.12022},
  year={2023}
}

@article{liu2026SeedEvolveX,
  author  = {Liu, Shiyu and Long, Meixiu and Yang, Dan and Yang, Junming and Wang, Junjie and Liu, Lei and Zhang, Lin and Shen, Yue and Wang, Jian and Gu, Jinjie},
  title   = {{Seed-Evolve-X}: Synthesizing diverse agentic tasks through multi-Strategy evolution},
  journal = {arXiv preprint arXiv:2611.38911},
  year    = {2026},
  url     = {https://arxiv.org/abs/2611.38911}
}

@inproceedings{patwardhan2026gdpval,
  title={Gdpval: Evaluating ai model performance on real-world economically valuable tasks},
  author={Patwardhan, Tejal and Dias, Rachel and Proehl, Elizabeth and Kim, Grace and Wang, Michele and Watkins, Olivia and Fishman, Simon and Aljubeh, Marwan and Thacker, Phoebe and Fauconnet, Laurance and others},
  booktitle={International Conference on Learning Representations},
  volume={2026},
  pages={24005--24040},
  year={2026}
}

@article{sun2026agents,
  title={Agents' last exam},
  author={Sun, Yiyou and Han, Xinyang and Zhang, Weichen and Liu, Xiang and Pang, Yuanbo and Wang, Tianyu and Cao, Yuhan and Huang, Yixiao and Zhang, Zhaowei and Duroiu, Chris and others},
  journal={arXiv preprint arXiv:2606.05405},
  year={2026}
}

@article{shi2026tauknowledge,
  title   = {{$\tau$}-Knowledge: Evaluating Conversational Agents over Unstructured Knowledge},
  author  = {Shi, Quan and Zytek, Alexandra and Razavi, Pedram and
             Narasimhan, Karthik and Barres, Victor},
  journal = {arXiv preprint arXiv:2603.04370},
  year    = {2026},
  url     = {https://arxiv.org/abs/2603.04370}
}

@inproceedings{li2026toolathlon,
  title     = {The Tool Decathlon: Benchmarking Language Agents for Diverse,
               Realistic, and Long-Horizon Task Execution},
  author    = {Li, Junlong and Zhao, Wenshuo and Zhao, Jian and Zeng, Weihao and
               Wu, Haoze and Wang, Xiaochen and Ge, Rui and Cao, Yuxuan and
               Huang, Yuzhen and Liu, Wei and Liu, Junteng and Su, Zhaochen and
               Guo, Yiyang and Zhou, Fan and Zhang, Lueyang and Michelini, Juan and
               Wang, Xingyao and Yue, Xiang and Zhou, Shuyan and Neubig, Graham and
               He, Junxian},
  booktitle = {International Conference on Learning Representations},
  year      = {2026},
  url       = {https://openreview.net/forum?id=z53s5p0qhf}
}

@article{bandi2026mcpatlas,
  title   = {{MCP-Atlas}: A Large-Scale Benchmark for Tool-Use Competency
             with Real {MCP} Servers},
  author  = {Bandi, Chaithanya and Dumitru, Razvan-Gabriel and Hertzberg, Ben and
             Agarwal, Divyansh and Boo, Geobio and Polakam, Tejas and Hassaan, Sami and
             Da, Jeff and Kim, HiJae and Gupta, Vipul and Sharma, Manasi and
             Park, Andrew and Dimakis, Martin and Hernandez Montoya, Ernesto Gabriel and
             Rambado, Dan and Salazar, Ivan and Cruz, Rafael and Rezaei, MohammadHossein and
             Rane, Chetan and Levin, Ben and Zhang, Daniel Yue and Kenstler, Brad and
             Liu, Bing},
  journal = {arXiv preprint arXiv:2602.00933},
  year    = {2026},
  url     = {https://arxiv.org/abs/2602.00933v3}
}

@article{shepard2026automationbench,
  title   = {{AutomationBench}},
  author  = {Shepard, Daniel and Salimans, Robin},
  journal = {arXiv preprint arXiv:2604.18934},
  year    = {2026},
  url     = {https://arxiv.org/abs/2604.18934}
}

@article{zhu2026telemedbench,
  author  = {Zhu, Yalun and Liu, Xuanzhang and Wei, Cheng and Ye, Zhiling and Wang, Jian and Gu, Jinjie and Zhu, Zuyi},
  title   = {{TeleMedBench}: Evaluating Clinical Agents in Interactive Online Consultations},
  journal = {arXiv preprint arXiv:2611.38796},
  year    = {2026},
  url     = {https://arxiv.org/abs/2611.38796}
}

@article{kimi2025linear,
  author  = {{Kimi Team}},
  title   = {{Kimi Linear}: An Expressive, Efficient Attention Architecture},
  journal = {arXiv preprint arXiv:2510.26692},
  year    = {2025},
  url     = {https://arxiv.org/abs/2510.26692}
}

@article{deepseek2024v2,
  author  = {{DeepSeek-AI}},
  title   = {{DeepSeek-V2}: A Strong, Economical, and Efficient Mixture-of-Experts Language Model},
  journal = {arXiv preprint arXiv:2405.04434},
  year    = {2024},
  url     = {https://arxiv.org/abs/2405.04434}
}

@article{qwen2025qwen3,
  author  = {{Qwen Team}},
  title   = {{Qwen3} Technical Report},
  journal = {arXiv preprint arXiv:2505.09388},
  year    = {2025},
  url     = {https://arxiv.org/abs/2505.09388}
}

@article{johnson2023mimiciv,
  author  = {Johnson, Alistair E. W. and others},
  title   = {{MIMIC-IV}, a Freely Accessible Electronic Health Record Dataset},
  journal = {Scientific Data},
  volume  = {10},
  pages   = {1},
  year    = {2023},
  doi     = {10.1038/s41597-022-01899-x},
  url     = {https://www.nature.com/articles/s41597-022-01899-x}
}

@article{zheng2025gspo,
  author  = {Zheng, Chujie and Liu, Shixuan and Li, Mingze and others},
  title   = {Group Sequence Policy Optimization},
  journal = {arXiv preprint arXiv:2507.18071},
  year    = {2025},
  url     = {https://arxiv.org/abs/2507.18071}
}

@misc{terminalbench2026v21,
  author = {{Terminal-Bench Team}},
  title  = {{Terminal-Bench 2.1}: A Revision of {Terminal-Bench 2.0}},
  year   = {2026},
  url    = {https://www.tbench.ai/news/terminal-bench-2-1}
}

@misc{terminalbench2026v4,
  author = {{Terminal-Bench Team}},
  title  = {{Terminal-Bench 4.0}},
  year   = {2026},
  url    = {https://www.tbench.ai/news/terminal-bench-4-0}
}

@misc{artificialanalysis2026gdpvalaa,
  author = {{Artificial Analysis}},
  title  = {{GDPval-AA v2.1} Benchmark and Methodology},
  year   = {2026},
  url    = {https://artificialanalysis.ai/evaluations/gdpval-aa},
  note   = {Accessed December 8, 2026}
}

@misc{medlonghallu,
  author = {{MedLongHallu Team}},
  title  = {{MedLongHallu: Medical Long Hallucination benchmark(MedLongHallu)}},
  year   = {2026},
  url    = {https://huggingface.co/datasets/inclusionAI/MedLongHallu}}

@inproceedings{wang-etal-2026-webclipper,
    title = "{W}eb{C}lipper: Efficient Evolution of Web Agents with Graph-based Trajectory Pruning",
    author = "Wang, Junjie  and
      Xie, Zequn  and
      Yang, Dan  and
      Feng, Jie  and
      Shen, Yue  and
      Sun, Duolin  and
      Long, Meixiu  and
      Jiao, Yihan  and
      Tan, Zhehao  and
      Wang, Jian  and
      Wei, Peng  and
      Gu, Jinjie",
    editor = "Liakata, Maria  and
      Moreira, Viviane P.  and
      Zhang, Jiajun  and
      Jurgens, David",
    booktitle = "Proceedings of the 64th Annual Meeting of the {A}ssociation for {C}omputational {L}inguistics (Volume 1: Long Papers)",
    month = jul,
    year = "2026",
    address = "San Diego, California, United States",
    publisher = "Association for Computational Linguistics",
    url = "https://aclanthology.org/2026.acl-long.988/",
    doi = "10.18653/v1/2026.acl-long.988",
    pages = "21646--21666",
    ISBN = "979-8-89176-390-6",
}

@misc{xie2026slimsearchertrainingefficiencyawareweb,
      title={SlimSearcher: Training Efficiency-Aware Web Agents via Adaptive Reward Gating}, 
      author={Zequn Xie and Junjie Wang and Dan Yang and Jie Feng and Yue Shen and Jian Wang and Jinjie Gu},
      year={2026},
      eprint={2606.07074},
      archivePrefix={arXiv},
      primaryClass={cs.LG},
      url={https://arxiv.org/abs/2606.07074}, 
}
